\documentclass[journal]{IEEEtran}
\usepackage{amsmath,amsfonts}
\usepackage{algorithm,algpseudocode}
\usepackage{marvosym}

\usepackage{array}
\usepackage[caption=false,font=normalsize,labelfont=sf,textfont=sf]{subfig}
\usepackage{textcomp}
\usepackage{stfloats}
\usepackage{url}
\usepackage{verbatim}
\usepackage{graphicx}
\usepackage[normalem]{ulem}
\usepackage{makecell}   

\usepackage{graphicx}
\usepackage{capt-of}
\usepackage{etoolbox}

\usepackage{cite}
\usepackage{graphicx}
\usepackage{amssymb}
\usepackage{booktabs}
\usepackage{multirow}

\usepackage[colorlinks=true,linkcolor=blue,citecolor=blue,urlcolor=blue]{hyperref}

\usepackage[table]{xcolor}
\definecolor{oursgray}{RGB}{235,235,235}
\newcommand{\bestresult}[1]{\textbf{#1}}
\newcommand{\secondresult}[1]{\underline{#1}}
\usepackage[capitalize]{cleveref}
\Crefname{section}{Section}{Sections}
\Crefname{table}{Table}{Tables}
\Crefname{figure}{Figure}{Figures}
\usepackage{pifont}

\ifCLASSINFOpdf
\else
\fi
\begin{document}

\title{FA-TPGDiff: Fine-Grained and Adaptive Triple-Prior Guided Diffusion for Image Restoration}

\author{
Yanjie~Tu,
Qingsen~Yan\textsuperscript{\Letter},
Wei~Tang,
Axi~Niu,
Haokui~Zhang,
and~Jiantao~Zhou,~\IEEEmembership{Senior~Member,~IEEE}

\thanks{This work was supported by the National Natural Science Foundation of China under Grants 62622125, 62672410, 62301432, 62306240, and 62576267.}%
\IEEEcompsocitemizethanks{%
\IEEEcompsocthanksitem Y. Tu, Q. Yan, W. Tang, A. Niu, and H. Zhang are with Northwestern Polytechnical University, Xi'an 710129, China. E-mail: yanjietu@mail.nwpu.edu.cn, \{qingsenyan, nax, hkzhang\}@nwpu.edu.cn, tangwei7979@126.com. \emph{(Corresponding author: Qingsen Yan.)}
\IEEEcompsocthanksitem J. Zhou is with the University of Macau, Macau 999078, China. E-mail: (jtzhou@um.edu.mo).

}
}

\makeatletter
\apptocmd{\@maketitle}{%
    \vspace{0.3cm}
    \begin{center}
        \includegraphics[width=0.975\textwidth]{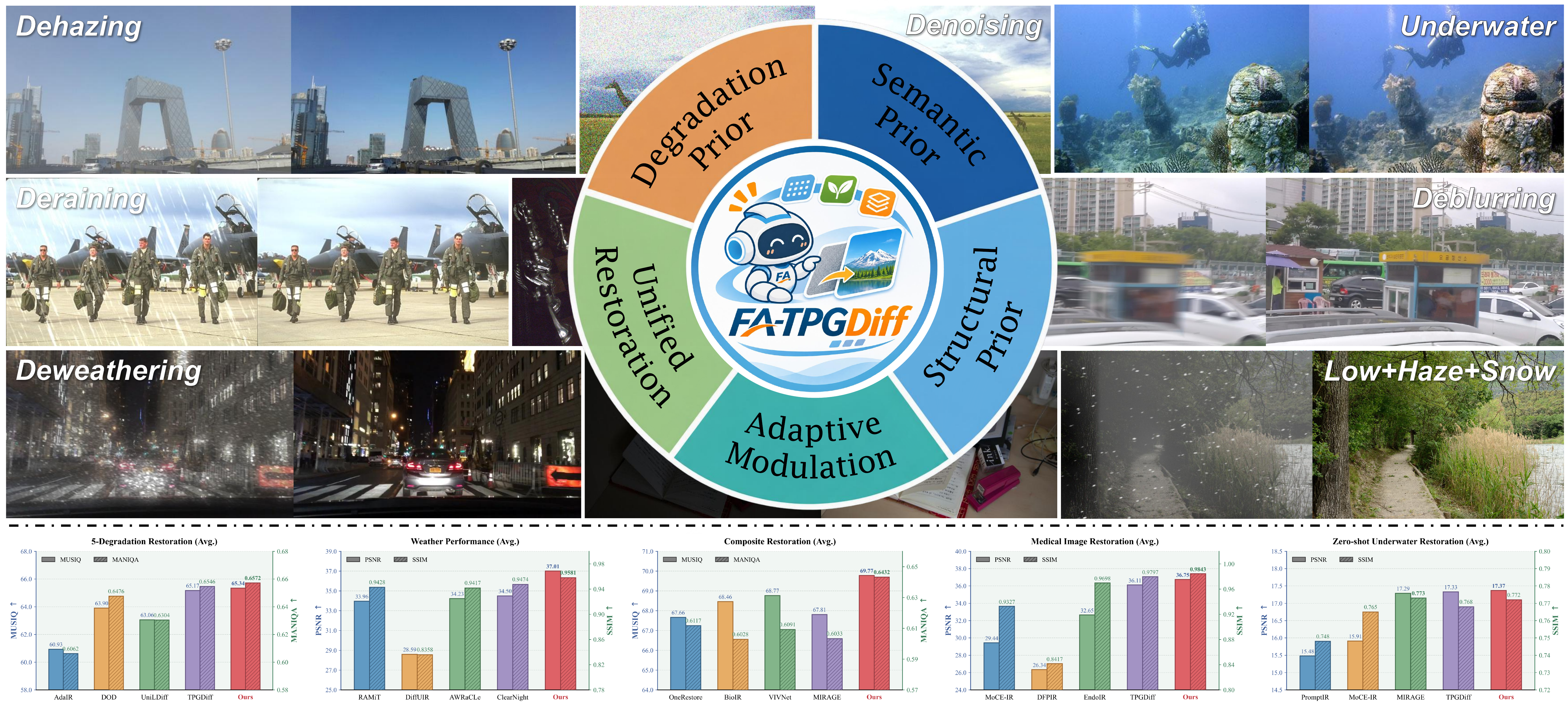}
        \setcounter{figure}{0}
        \captionof{figure}{By integrating fine-grained triple-prior learning with adaptive prior modulation, FA-TPGDiff achieves effective image restoration across diverse degradation types and imaging domains. Visual results and quantitative comparisons demonstrate its effectiveness in multi-degradation, adverse-weather, composite-degradation, medical image, and zero-shot underwater image restoration.}
        \label{fig_intro_compare}
    \end{center}
    \vspace{-0.8cm}
}{}{\PackageError{Teaser}{Failed to patch maketitle}{}}
\makeatother

\maketitle
\IEEEpeerreviewmaketitle

\begin{abstract}
All-in-one image restoration aims to address diverse degradations with a  unified model. Existing methods typically extract priors from degraded images to guide restoration. However, it is difficult to learn accurate priors because local degradations can be easily confused with image content. Moreover, as degradation and content continuously change throughout the restoration process, it is challenging for models to adapt prior guidance to all restoration states.  
To address these challenges, we propose FA-TPGDiff, a diffusion-based image restoration framework that integrates fine-grained prior learning (FPL) with adaptive prior modulation (APM) to enhance degradation removal and content preservation. To learn more accurate priors, FPL captures fine-grained representations of degradation and image content through multiband statistical supervision, semantic distillation, and structural neighborhood relation alignment. Furthermore, to adapt to changes in the restoration state, APM adjusts prior guidance through spatiotemporal degradation gating, similarity-based semantic fusion, and structure-guided differential aggregation of neighborhood features. Extensive experiments demonstrate the effectiveness and generalization ability of FA-TPGDiff across diverse degradations and image domains. The source code is available at \href{https://github.com/leoyjTu/FA-TPGDiff.git}{FA-TPGDiff}.
\end{abstract}

\begin{IEEEkeywords}
All-in-One Image Restoration; Diffusion Models; Triple-Prior Learning; Adaptive Prior Modulation.
\end{IEEEkeywords}

\maketitle
\section{Introduction}
Image restoration (IR) is a fundamental task in computer vision that aims to recover high-quality images from degraded observations. It has broad applications in autonomous driving~\cite{drive}, remote sensing~\cite{remote}, and medical imaging~\cite{medical}. Real-world images are often affected by noise~\cite{denoise}, rain~\cite{derain}, haze~\cite{dehaze}, low-light conditions~\cite{low-light}, and blur~\cite{deblur}, which may occur individually or in combination. Conventional IR methods typically employ separate models for specific degradation types, limiting their applicability to complex and varying imaging conditions. To address this challenge, all-in-one image restoration (AiOIR)~\cite{survey, adair, dvanet} aims to handle multiple types of degradation within a single model.

Many AiOIR methods use convolutional neural networks or Transformers to predict a single restored image directly from a degraded observation. They adapt to different types of degradation through degradation representation learning~\cite{airnet,unirestorer}, prompt-based guidance~\cite{promptir,palrestorer,datprlir}, or adaptive feature modulation~\cite{adair}. However, when degradation obscures fine details, the same degraded observation may correspond to multiple plausible restorations. Conditional diffusion models effectively capture this uncertainty by learning the conditional distribution of clean images given a degraded observation~\cite{ir-sde}. Although the generated details may appear realistic, they can still deviate from the original image content. To address this issue, existing methods introduce degradation-aware conditioning~\cite{da-clip,diff-restorer}, visual instructions~\cite{defusion}, or pretrained diffusion priors~\cite{unildiff} to guide the restoration process.

However, learning accurate priors from degraded images remains challenging because models can easily confuse local degradations with image content. For example, rain streaks and object edges may exhibit similar directional characteristics~\cite{rain100l}, while noise and fine textures may produce similar high-frequency responses. Such ambiguity makes it difficult to accurately characterize local degradation effects while maintaining consistent semantic and structural representations of image content. Moreover, both residual degradation and the visibility of image details change throughout reverse diffusion~\cite{ir-sde}. As rain streaks gradually fade, directional responses in the same region may increasingly stem from object edges, and the guidance required from each prior changes accordingly. These changes make it challenging to adapt prior guidance to different restoration states. If prior guidance fails to adapt to the current restoration state, the model may leave residual degradations or inadvertently remove image details, leading to under-restoration or over-restoration.
\begin{figure}[t]
    \centering
    \includegraphics[width=\columnwidth]{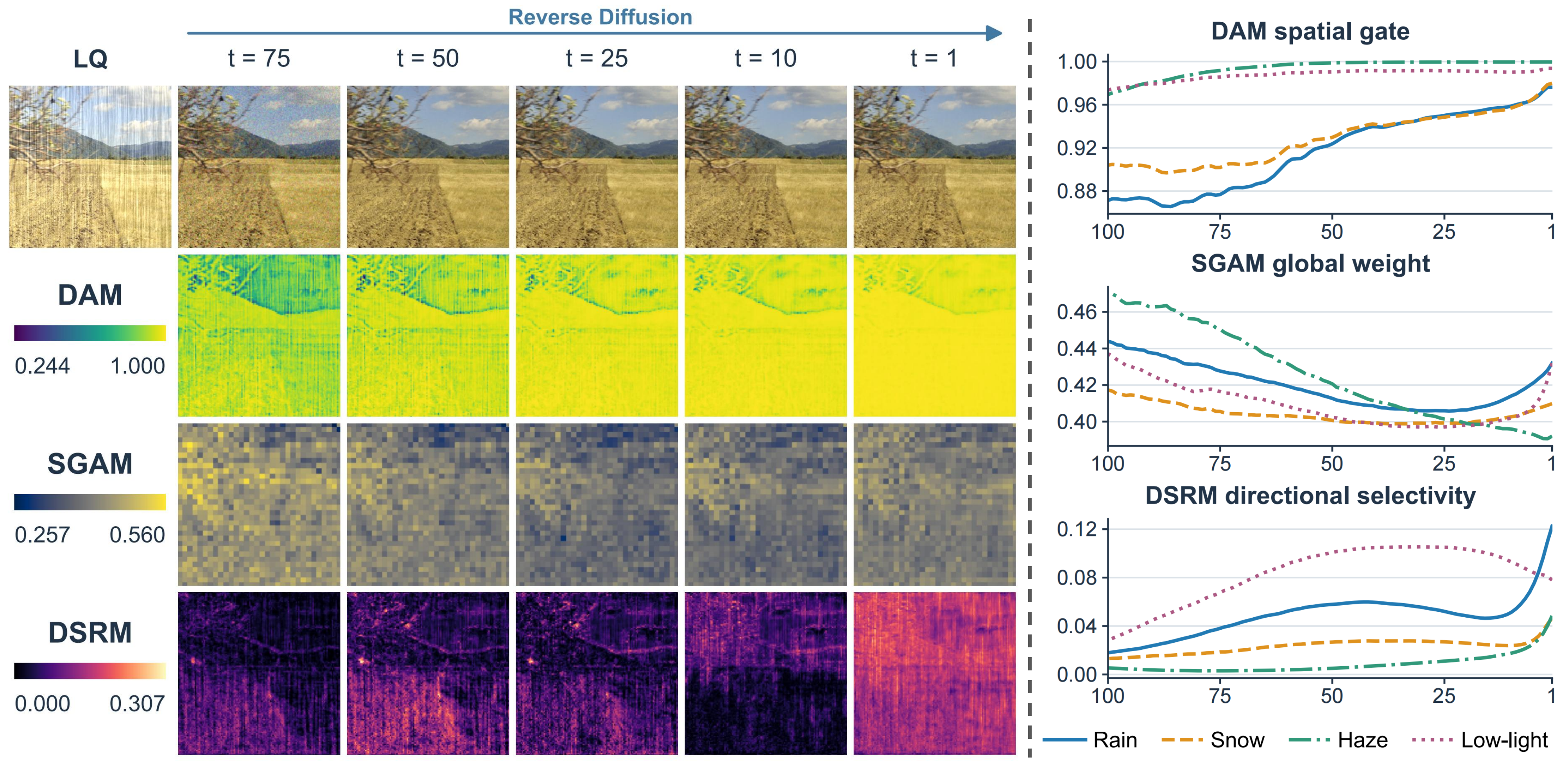}
    \caption{Adaptive prior modulation during reverse diffusion. Left: a rainy input (LQ), clean image estimates at five timesteps, and maps of the DAM spatial gate, SGAM global semantic weight, and DSRM directional selectivity. Right: mean responses over timesteps for four degradation types.}
    \label{fig:apm_evolution}
\end{figure}

To address these challenges, we propose Fine-Grained and Adaptive Triple-Prior Guided Diffusion (FA-TPGDiff), an extension of our conference model TPGDiff~\cite{tpgdiff}. Specifically, fine-grained prior learning (FPL) exploits both differences and consistencies between paired degraded and clean images to learn three priors. It characterizes local degradation effects through statistical supervision across multiple frequency bands and enhances the consistency of semantic and structural representations within each pair through global and local semantic distillation and multi-scale neighborhood relation alignment, respectively. To accommodate the evolving restoration state, adaptive prior modulation (APM) integrates the three priors at different levels of the denoising network and adaptively adjusts the guidance from each prior based on the current denoising features and diffusion timestep. Fig.~\ref{fig_intro_compare} presents restoration results across different degradation conditions and imaging domains, while Fig.~\ref{fig:apm_evolution} illustrates how modulation responses vary across spatial locations, diffusion timesteps, and degradation types.

Our main contributions are as follows:
\begin{itemize}    
    \item We propose FA-TPGDiff, a triple-prior guided diffusion framework that combines fine-grained prior learning and adaptive prior modulation for all-in-one image restoration under complex degradations.

    \item We develop FPL to learn fine-grained representations of degradation and image content through multiband statistical supervision, global and local semantic distillation, and multi-scale neighborhood relation alignment.

    \item We introduce APM, which adaptively adjusts prior guidance at different levels of the denoising network based on the current denoising features and diffusion timestep to accommodate the evolving restoration state.

    \item Extensive experiments demonstrate the effectiveness of FA-TPGDiff in single-degradation, multi-degradation, and composite-degradation image restoration. Results on medical and remote sensing images further demonstrate its applicability across imaging domains.
\end{itemize}

FA-TPGDiff replaces degradation classification in our conference model TPGDiff~\cite{tpgdiff} with multiband statistical supervision to capture local degradation effects. To improve the consistency of content representations, we learn multi-scale neighborhood relations and extend global semantic distillation to local features and their pairwise similarities. We adapt hierarchical prior guidance to the evolving restoration state through state-aware local gating, adaptive fusion of global and local semantics, and dynamic neighborhood weighting. Additional experiments cover composite degradations, adverse nighttime weather, medical and remote sensing image restoration, and zero-shot underwater image enhancement.
\begin{figure*}[t]
    \centering
    \includegraphics[width=\linewidth]{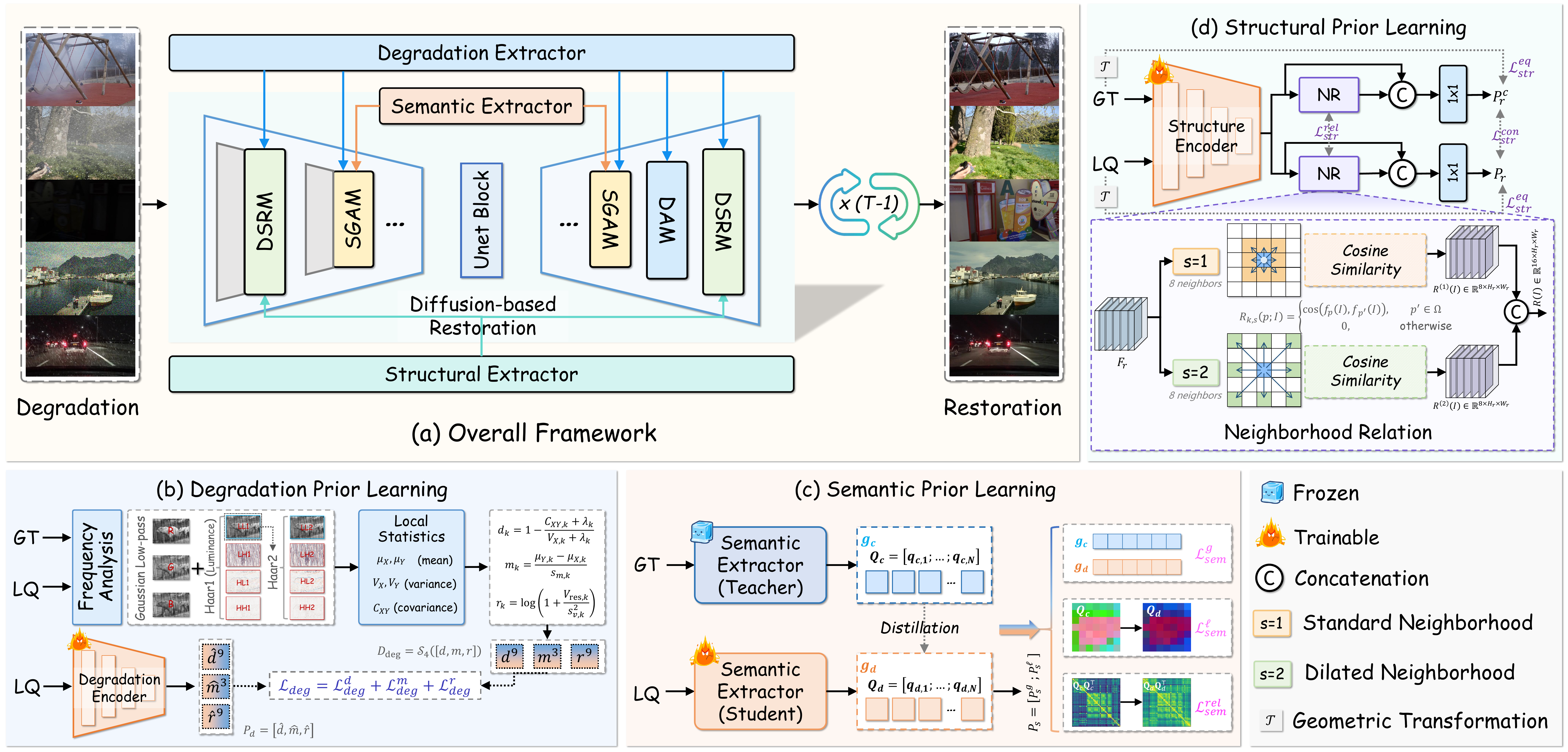}
    \caption{Overview of FA-TPGDiff. (a) Overall framework integrating fine-grained prior learning (FPL) and adaptive prior modulation (APM). (b) Degradation prior learning via multi-frequency degradation effect learning (MDEL). (c) Semantic prior learning via global and local semantic distillation and patch relation alignment. (d) Structural prior learning via multi-scale neighborhood relation alignment.}
    \label{fig_Framework}
\end{figure*}

\section{Related Work}
\subsection{Single-Task Image Restoration}
Single-task image restoration methods typically tailor network architectures or training objectives to specific degradations. For Gaussian denoising, DnCNN~\cite{dncnn} learns to predict the noise residual. MSPFN~\cite{mspfn} progressively fuses multi-scale rain streak features for deraining, while CSUD~\cite{csud} combines a channel consistency prior with self-reconstruction for unsupervised deraining. For dehazing, DehazeFormer~\cite{dehazeformer} adapts the Swin Transformer by modifying normalization and spatial aggregation, while IPC-Dehaze~\cite{dehaze} iteratively refines code predictions using a pretrained VQGAN codebook. Retinexformer~\cite{low-light} combines Retinex-based illumination estimation with illumination-guided attention for low-light enhancement. EVSSM~\cite{evssm} employs geometric transformations before visual scanning to capture nonlocal dependencies for image deblurring. Despite their effectiveness on individual tasks, these methods are generally limited in their ability to handle multiple degradation types within a single model.

\subsection{All-in-One Image Restoration}
AiOIR aims to handle multiple degradation types within a single model. AirNet~\cite{airnet} learns degradation representations through contrastive learning, while PromptIR~\cite{promptir} generates input-conditioned prompts to guide restoration. AdaIR~\cite{adair} adaptively extracts low- and high-frequency features and modulates them bidirectionally. SASFormer~\cite{sasformer} adapts channel and spatial attention to different network stages. DFPIR~\cite{dfpir} mitigates task interference through degradation-aware channel shuffling and attention masking, while MoCE-IR~\cite{moceir} adaptively routes inputs to experts of varying computational complexity. WeatherCycle~\cite{weathercycle} learns multi-weather restoration from unpaired images through color space decoupling and cycle learning. These methods typically predict a single reconstruction, although multiple clean images may be consistent with the same degraded observation. This ambiguity motivates the use of conditional diffusion models to learn the distribution of clean images given degraded observations.

\subsection{Diffusion-based Image Restoration}
DiffIR~\cite{diffir} uses diffusion to estimate a compact restoration prior for efficient image reconstruction, while SSP-IR~\cite{ssp-ir} exploits semantic and structural priors to guide the diffusion process. Recent studies further explore degradation-adaptive diffusion for image restoration. DOD~\cite{dod} combines multi-degradation feature modulation with conditional low-rank adaptation for one-step restoration. UniLDiff~\cite{unildiff} dynamically aligns degraded image features with latent representations at each denoising step. RDBM~\cite{rdbm} uses degradation residuals to spatially adapt noise injection and removal in a diffusion bridge. However, models can easily confuse local degradations with image content, making it difficult to learn accurate priors. Moreover, fixed prior guidance cannot adapt to the evolving restoration state. Building on TPGDiff~\cite{tpgdiff}, FA-TPGDiff learns fine-grained degradation, semantic, and structural priors and adaptively adjusts the guidance from each prior based on the current denoising features and diffusion timestep.

\section{Methodology}
We first present an overview of FA-TPGDiff, followed by a detailed description of fine-grained triple-prior learning. We then explain how the three priors are integrated at different network levels and adaptively modulated according to the restoration state.

\subsection{Overall Framework}
Through fine-grained prior learning and adaptive prior modulation, FA-TPGDiff aims to enhance degradation removal and content preservation. Let $\mathrm{x}_0$ denote a clean image and $\mathrm{y}=\mathcal{D}(\mathrm{x}_0)$ its degraded observation, where $\mathcal{D}$ represents an unknown degradation process. As shown in Fig.~\ref{fig_Framework}, FA-TPGDiff follows a two-stage training scheme comprising FPL and APM.

In Stage~I, we jointly train three prior extractors using paired clean and degraded images. The degradation branch employs Multi-Frequency Degradation Effect Learning (MDEL) to capture degradation-induced changes in local statistics across frequency bands. The semantic branch distills global and patch-level features and aligns pairwise patch similarities between the teacher and student. The structural branch learns multi-scale neighborhood relations to capture local spatial structures. During restoration, all three priors are extracted solely from $\mathrm{y}$:
\begin{equation}
\mathrm{P}_d=\mathcal{E}_d(\mathrm{y}),\quad
\mathrm{P}_s=\mathcal{E}_s(\mathrm{y}),\quad
\mathrm{P}_r=\mathcal{E}_r(\mathrm{y}),
\end{equation}
where $\mathcal{E}_d$, $\mathcal{E}_s$, and $\mathcal{E}_r$ denote the degradation, semantic, and structural prior extractors, respectively.

In Stage~II, we adopt the mean-reverting diffusion process of IR-SDE~\cite{ir-sde} with $\mathrm{y}$ as the long-term mean. APM integrates the three priors into different levels of a conditional U-Net and adaptively adjusts their influence based on the current denoising features and diffusion timestep. The degradation prior modulates the timestep embedding and guides gated local affine transformations in intermediate decoder layers. In deep layers, cross-attention adaptively fuses global and local semantic information to guide content reconstruction. In shallow and intermediate layers, the structural prior guides the dynamic aggregation of feature differences between each location and its neighbors. Given the diffusion state $\mathrm{x}_t$ at timestep $t$, the prior-guided network $\mathcal{F}_{\theta}$ predicts the noise as
\begin{equation}
\hat{\epsilon}_t=\mathcal{F}_{\theta}
(\mathrm{x}_t,\mathrm{y},t;\mathrm{P}_d,\mathrm{P}_s,\mathrm{P}_r).
\end{equation}
Following IR-SDE~\cite{ir-sde} and TPGDiff~\cite{tpgdiff}, we derive the reverse-step mean from the predicted noise. With the prior extractors frozen, we jointly train the denoiser and the global degradation projection module by minimizing the $\ell_1$ distance between the predicted and target posterior means. At inference, we follow the posterior sampling procedure of TPGDiff.

\subsection{Fine-Grained Prior Learning}
Fine-grained prior learning aims to capture degradation-induced statistical changes while maintaining the consistency of content representations. To this end, we learn degradation, semantic, and structural priors from multiband local statistics, global and local semantics, and multi-scale neighborhood relations, respectively.

\subsubsection{Degradation Prior Learning}
Image-level degradation classification supervision inadequately captures variations in degradation effects across spatial regions and frequency bands. Moreover, a single statistic may respond similarly to different degradations. To address these limitations, we propose multi-frequency degradation effect learning (MDEL), which trains the encoder $\mathcal{E}_d$ to predict three complementary multiband statistical descriptors from a degraded image. Together, these descriptors form the degradation prior.

As illustrated in Fig.~\ref{fig_Framework}(b), for both $\mathrm{x}_0$ and $\mathrm{y}$, we combine three Gaussian-smoothed RGB channels with six luminance detail subbands from a two-scale undecimated Haar transform~\cite{undecimated}. At the second scale, we apply Haar filters with dilation $2$ to the first-scale LL subband. For the clean and degraded feature maps $X_k$ and $Y_k$ in channel $k$, we compute local means $\mu_{X,k},\mu_{Y,k}$, variances $V_{X,k},V_{Y,k}$, and covariance $C_{XY,k}$ using a normalized Gaussian window $w$. Minimizing $\operatorname{Var}_w(Y_k-aX_k)+\lambda_k(a-1)^2$ over $a$ yields the local linear response coefficient
\begin{equation}
a_k=\frac{C_{XY,k}+\lambda_k}{V_{X,k}+\lambda_k}.
\end{equation}
The penalty pulls $a_k$ toward unity when $V_{X,k}$ is small. We define the signed response change, normalized mean shift, and log-scaled residual variance as
\begin{equation}
\begin{aligned}
d_k &= 1-a_k,\\
m_k &= \frac{\mu_{Y,k}-\mu_{X,k}}{s_{m,k}},\\
r_k &= \log\!\left(1+\frac{V_{\mathrm{res},k}}
{s_{v,k}^2}\right),
\end{aligned}
\end{equation}
where $[z]_+=\max(z,0)$ and $V_{\mathrm{res},k}=[V_{Y,k}+a_k^2V_{X,k}-2a_kC_{XY,k}]_+$ denotes the residual variance. We compute $d_k$ and $r_k$ for all nine channels and $m_k$ only for the three low-pass RGB channels. Concatenating these maps and subsampling both spatial axes with stride $4$ yields the 21-channel target $\mathrm{D}_{\mathrm{deg}}=\mathcal{S}_4([\mathrm{d},\mathrm{m},\mathrm{r}])$.
The encoder fuses local details with multi-scale context to predict $\mathrm{P}_d=\mathcal{E}_d(\mathrm{y})=[\hat{\mathrm{d}},\hat{\mathrm{m}},\hat{\mathrm{r}}]$. We supervise $\mathrm{P}_d$ with $\mathrm{D}_{\mathrm{deg}}$ over valid locations using
\begin{equation}
\mathcal{L}_{\mathrm{deg}}=\mathcal{L}_{\mathrm{deg}}^d
+\mathcal{L}_{\mathrm{deg}}^m+\mathcal{L}_{\mathrm{deg}}^r.
\end{equation}
The response and mean-shift terms use smooth $\ell_1$ losses, with the response term weighted by $V_{X,k}/(V_{X,k}+\tau_k)$. The residual term combines smooth $\ell_1$ regression weighted by $1+\alpha_r|r_k|$ with spatial Pearson correlation and gradient consistency losses. We calibrate $\lambda_k$, $\tau_k$, $s_{m,k}$, and $s_{v,k}^2$ per channel on the training set.
\begin{figure*}[t]
    \centering
    \includegraphics[width=0.975\textwidth]{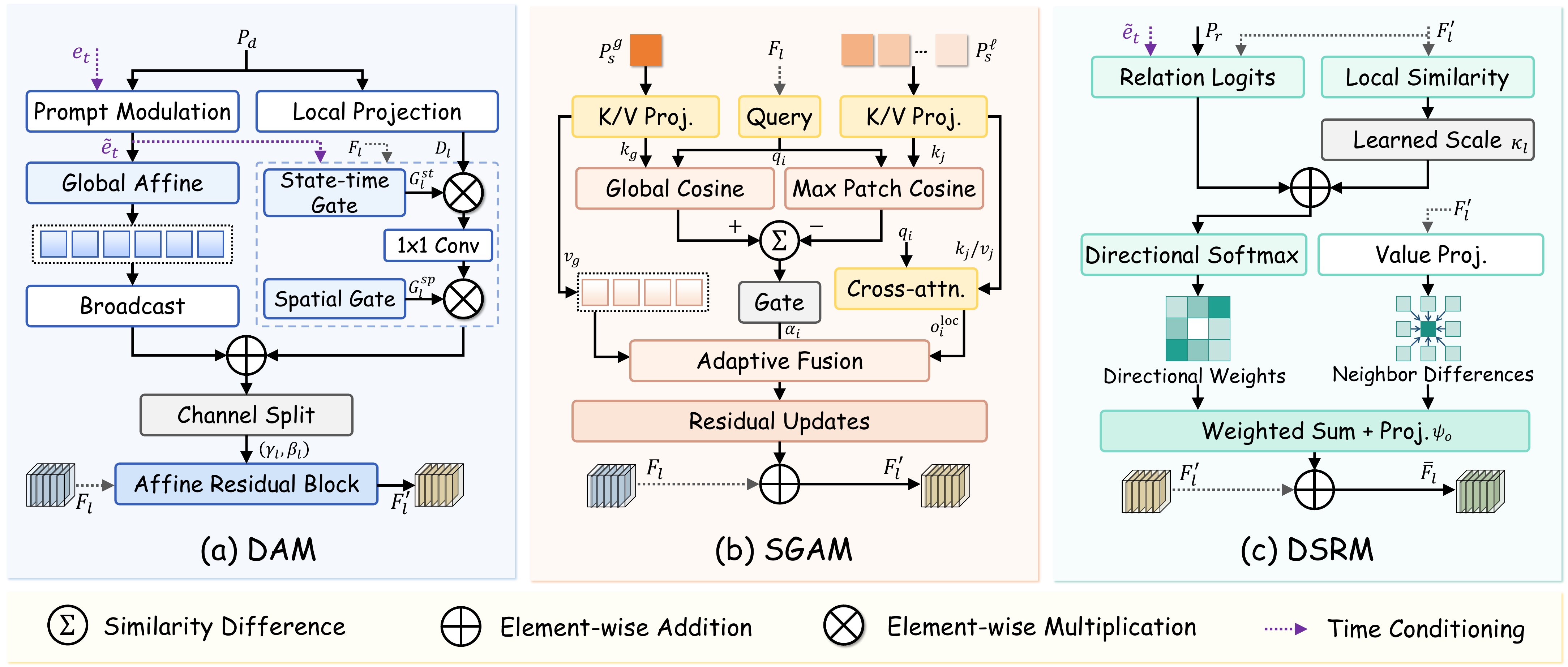}
    \caption{The three components of adaptive prior modulation (APM). (a) Degradation-Adaptive Modulation (DAM). (b) Semantic-Guided Attention Modulation (SGAM). (c) Dynamic Structure Relation Modulation (DSRM).}
    \label{fig:modulation}
\end{figure*}

\subsubsection{Semantic Prior Learning}
To enhance the consistency of global and local semantic representations between clean and degraded images, we use a frozen CLIP~\cite{clip} ViT-B/32 image encoder as the teacher and its trainable copy $\mathcal{E}_{\mathrm{s}}$ as the student. As shown in Fig.~\ref{fig_Framework}(c), the teacher extracts a global semantic feature $g_{\mathrm{c}}\in\mathbb{R}^{1\times D}$ and local patch features $Q_{\mathrm{c}}\in\mathbb{R}^{N\times D}$ from the clean image $x_0$, while the student extracts the corresponding features $g_{\mathrm{d}}$ and $Q_{\mathrm{d}}$ from the degraded observation $y$. Both encoders apply layer normalization and linear projection followed by token-wise $\ell_2$ normalization. With both inputs resized to $224\times224$, we have $N=49$ and $D=512$.

Let $q_{\mathrm{c},i}$ and $q_{\mathrm{d},i}$ denote the $i$-th rows of $Q_{\mathrm{c}}$ and $Q_{\mathrm{d}}$, respectively. We define the global semantic loss and the discrepancy between corresponding patches as
\begin{equation}
\begin{aligned}
\mathcal{L}_{\mathrm{sem}}^{\mathrm{g}} &= 1-\cos(g_{\mathrm{d}},g_{\mathrm{c}}),\\
\delta_i &= 1-\cos(q_{\mathrm{d},i},q_{\mathrm{c},i}).
\end{aligned}
\end{equation}
Since degradation can affect regions differently, we assign higher distillation weights to patches with larger discrepancies. For each image pair, we compute
\begin{equation}
\begin{aligned}
w_i &= \operatorname{sg}\!\left(
\frac{\exp(\delta_i/\tau_\ell)}
{\sum_{j=1}^{N}\exp(\delta_j/\tau_\ell)}\right),\\
\mathcal{L}_{\mathrm{sem}}^\ell &= \sum_{i=1}^{N}w_i\delta_i,
\end{aligned}
\end{equation}
where $\tau_\ell=0.1$ is the temperature and $\operatorname{sg}$ stops gradients through the weights.
Inspired by similarity-preserving distillation~\cite{spkd}, we match the cosine similarity of each patch pair in $y$ to that of the same pair in $x_0$ using
\begin{equation}
\mathcal{L}_{\mathrm{sem}}^{\mathrm{rel}}
=\frac{1}{N^2}\left\|
Q_{\mathrm{d}}Q_{\mathrm{d}}^\top-Q_{\mathrm{c}}Q_{\mathrm{c}}^\top
\right\|_1,
\end{equation}
where $\|\cdot\|_1$ denotes the entrywise $\ell_1$ norm. The semantic loss for each image pair is
\begin{equation}
\mathcal{L}_{\mathrm{sem}}=
\lambda_{\mathrm{g}}\mathcal{L}_{\mathrm{sem}}^{\mathrm{g}}+
\lambda_\ell\mathcal{L}_{\mathrm{sem}}^\ell+
\lambda_{\mathrm{rel}}\mathcal{L}_{\mathrm{sem}}^{\mathrm{rel}},
\end{equation}
where $\lambda_{\mathrm{g}}$, $\lambda_\ell$, and $\lambda_{\mathrm{rel}}$ are weighting coefficients. We average this loss over each mini-batch.
For restoration, we freeze the student and concatenate its global and patch tokens to form the semantic prior
\begin{equation}
P_{\mathrm{s}}=\mathcal{E}_{\mathrm{s}}(y)
=[P_{\mathrm{s}}^{\mathrm{g}};P_{\mathrm{s}}^\ell].
\end{equation}

\subsubsection{Structural Prior Learning}
We characterize local structure through multi-scale neighborhood relations and enforce their consistency between clean and degraded images. As shown in Fig.~\ref{fig_Framework}(d), a shared convolutional backbone extracts $F_{\mathrm{r}}(I)=\mathcal{B}_{\mathrm{r}}(I)\in\mathbb{R}^{256\times16\times16}$ for $I\in\{x_0,y\}$. Let $f_p(I)$ be the feature vector at position $p$ on the grid $\Omega$. For each of the eight noncentral offsets $\Delta_k$ in a $3\times3$ window and each dilation $s\in\{1,2\}$, we set $p'=p+s\Delta_k$ and compute
\begin{equation}
R_{k,s}(p;I)=
\begin{cases}
\cos(f_p(I),f_{p'}(I)), & p'\in\Omega,\\
0, & \text{otherwise}.
\end{cases}
\end{equation}
We stack the 16 maps along the channel dimension to obtain $R(I)$ and fuse it with $F_{\mathrm{r}}(I)$ via
\begin{equation}
\mathcal{E}_{\mathrm{r}}(I)=
\operatorname{Conv}_{1\times1}\!\left([F_{\mathrm{r}}(I),R(I)]\right).
\end{equation}
The fused maps $P_{\mathrm{r}}^{\mathrm{c}}=\mathcal{E}_{\mathrm{r}}(x_0)$ and $P_{\mathrm{r}}=\mathcal{E}_{\mathrm{r}}(y)$ each have 256 channels.

We average-pool the input validity mask onto $\Omega$ and mark a cell as valid if it contains no padded pixels. The relation consistency loss $\mathcal{L}_{\mathrm{str}}^{\mathrm{rel}}$ is the mean absolute difference between $R(x_0)$ and $R(y)$ over valid center--neighbor pairs.
Since spatially constant features can minimize this loss, we use bidirectional contrastive learning to distinguish locations. For valid positions $i,j$ within each image pair, we define
\begin{equation}
\begin{aligned}
S_{ij} &= \cos(P_{\mathrm{r}}(i),P_{\mathrm{r}}^{\mathrm{c}}(j))/\tau_{\mathrm{con}},\\
\mathcal{L}_{\mathrm{str}}^{\mathrm{con}}
&= \tfrac{1}{2}\big[\operatorname{CE}(S)+\operatorname{CE}(S^\top)\big],
\end{aligned}
\end{equation}
where $\tau_{\mathrm{con}}=0.1$ and $\operatorname{CE}$ denotes mean row-wise cross-entropy with column $i$ as the target for row $i$. We average this loss over image pairs with at least two valid positions.

For each training mini-batch, we sample $\mathcal{T}$ uniformly from horizontal and vertical flips and rotations by $90^\circ$, $180^\circ$, and $270^\circ$. The equivariance loss $\mathcal{L}_{\mathrm{str}}^{\mathrm{eq}}$ compares $\mathcal{E}_{\mathrm{r}}(\mathcal{T}(I))$ with $\mathcal{T}(\mathcal{E}_{\mathrm{r}}(I))$ at jointly valid positions. It sums the mean cosine distance and $0.1$ times the mean elementwise smooth $\ell_1$ loss, both averaged over $x_0$ and $y$. The structural objective is
\begin{equation}
\mathcal{L}_{\mathrm{str}}=
\mathcal{L}_{\mathrm{str}}^{\mathrm{rel}}
+0.1\mathcal{L}_{\mathrm{str}}^{\mathrm{con}}
+0.5\mathcal{L}_{\mathrm{str}}^{\mathrm{eq}}.
\end{equation}
For restoration, we freeze $\mathcal{E}_{\mathrm{r}}$ and use $P_{\mathrm{r}}$ for dynamic structure relation modulation.

\subsection{Adaptive Prior Modulation}
APM adaptively adjusts the guidance provided by the three priors at different U-Net levels as the restoration state evolves. Fig.~\ref{fig:modulation} illustrates how each prior guides denoising. Degradation-adaptive modulation (DAM) adds a global prompt derived from $P_{\mathrm{d}}$ to the timestep embedding. DAM and dynamic structure relation modulation (DSRM) use this embedding and the current denoising features to predict local affine parameters and neighborhood weights, respectively. Semantic-guided attention modulation (SGAM) blends global and local responses by comparing each query's cosine similarity to the global key with its highest cosine similarity to any patch key.

\subsubsection{Degradation-Adaptive Modulation}
As shown in Fig.~\ref{fig:modulation}(a), DAM uses the 21-channel prior $P_{\mathrm{d}}=[\hat{d},\hat{m},\hat{r}]$ learned via MDEL for global conditioning and local modulation. Following TPGDiff~\cite{tpgdiff}, we use a global degradation descriptor $c_{\mathrm{d}}$ to augment the timestep embedding $e_t$,
\begin{equation}
\begin{aligned}
c_{\mathrm{d}} &= \phi_{\mathrm{c}}(\operatorname{GAP}(P_{\mathrm{d}})),\\
\tilde{e}_t &= e_t+\phi_{\mathrm{p}}\!\left(
\operatorname{softmax}(\phi_{\mathrm{w}}(c_{\mathrm{d}}))\odot p_{\mathrm{d}}\right),
\end{aligned}
\end{equation}
where $\operatorname{GAP}$ denotes global average pooling, $\phi_{\mathrm{c}}$ and $\phi_{\mathrm{w}}$ are distinct MLPs, and $\phi_{\mathrm{p}}$ is an affine projection. Softmax normalizes the weights over the 256 dimensions of the learnable prompt $p_{\mathrm{d}}$, and $\odot$ denotes elementwise multiplication. For a given $y$, the prompt contribution is fixed across timesteps.

Inspired by spatial feature transforms~\cite{sft}, we use the unpooled prior to modulate the first residual block in both intermediate decoder stages. At step $t$, let $F_l$ denote the input to block $l$ after skip concatenation. We resize $P_{\mathrm{d}}$ to match $F_l$ by bilinear interpolation. Separate $1\times1$ convolutions followed by SiLU map the resized prior and $F_l$ to $D_l$ and $H_l$, respectively. 
We broadcast a linear projection $T_l$ of $\tilde{e}_t$ across spatial positions. The state-time gate uses $H_l$ and $T_l$, while the spatial gate additionally incorporates $D_l$ and its interaction with $H_l$. Using pointwise mappings $\phi_{\mathrm{st}}$ and $\phi_{\mathrm{sp}}$, we compute
\begin{equation}
\begin{aligned}
G_l^{\mathrm{st}} &=
\sigma\!\left(\phi_{\mathrm{st}}(H_l+T_l)\right),\\
G_l^{\mathrm{sp}} &=
\sigma\!\left(\phi_{\mathrm{sp}}([D_l,H_l,H_l\odot D_l+T_l])\right),
\end{aligned}
\end{equation}
where $\sigma$ denotes the sigmoid and $[\cdot]$ denotes channel concatenation. At each location, the state--time gate $G_l^{\mathrm{st}}$ weights the 32 channels of $D_l$ individually. The spatial gate $G_l^{\mathrm{sp}}$ supplies a single weight for all local scales and shifts.
We combine spatially shared parameters and local corrections to obtain the scale offset $\gamma_l$ and shift $\beta_l$,
\begin{equation}
(\gamma_l,\beta_l) = \operatorname{Split}\!\Bigl[\phi_{\mathrm{g}}(\operatorname{SiLU}(\tilde{e}_t)) + \phi_{\mathrm{m}}(D_l\odot G_l^{\mathrm{st}})\odot G_l^{\mathrm{sp}}\Bigr],
\end{equation}
where $\phi_{\mathrm{g}}$ is an affine projection, $\phi_{\mathrm{m}}$ is a zero-initialized, bias-free $1\times1$ convolution, and $\operatorname{Split}$ divides the channels into two equal groups. The residual block then computes
\begin{equation}
\begin{aligned}
\tilde{F}_l^{\mathrm{d}} &=
\operatorname{SiLU}\!\left((1+\gamma_l)\odot\mathcal{C}_1(F_l)+\beta_l\right),\\
F'_l &= \operatorname{SiLU}\!\left(\mathcal{C}_2(\tilde{F}_l^{\mathrm{d}})\right)
+\mathcal{C}_{\mathrm{skip}}(F_l),
\end{aligned}
\end{equation}
where $\mathcal{C}_1$ and $\mathcal{C}_2$ are $3\times3$ convolutions and $\mathcal{C}_{\mathrm{skip}}$ is a $1\times1$ projection.

\subsubsection{Semantic-Guided Attention Modulation}
The frozen student encoder provides a global token $P_{\mathrm{s}}^g$ and $N$ patch tokens $P_{\mathrm{s}}^\ell$. As shown in Fig.~\ref{fig:modulation}(b), SGAM adaptively fuses their responses at the U-Net bottleneck and the deepest encoder and decoder stages. Separate key and value projections, shared across all semantic tokens, yield $(k_g,v_g)$ for the global token and $(k_j,v_j)$ for patch $j$. After a residual self-attention update, we project the layer-normalized denoising features into queries. For each head, the local response $o_i^{\mathrm{loc}}$ to the query $q_i$ at position $i$ aggregates all $N$ patch values $v_j$ with weights $\operatorname{softmax}_j(q_i^\top k_j/\sqrt{d_h})$, where $d_h=32$ is the head dimension.

We compute the global weight $\alpha_i$ from the difference between the query's cosine similarity to the global key and its highest cosine similarity to any patch key,
\begin{equation}
\begin{aligned}
\alpha_i &= \sigma\!\left(\eta\!\left[
\hat{q}_i^\top\hat{k}_g-
\max_{1\leq j\leq N}(\hat{q}_i^\top\hat{k}_j)
\right]+b\right),\\
o_i &= \alpha_i v_g+(1-\alpha_i)o_i^{\mathrm{loc}},
\end{aligned}
\end{equation}
where hats denote $\ell_2$ normalization of the projected queries and keys, $\sigma$ is the sigmoid function, and $\eta=\operatorname{softplus}(\rho)$. Within each SGAM block, the heads compute $\alpha_i$ separately but share the learnable scalars $\rho$ and $b$. We project the concatenated head outputs and add the result to the denoising tokens. After a residual feed-forward update, we reshape the tokens into a feature map, apply a zero-initialized $1\times1$ convolution, and add the result to the spatial Transformer's input.

\subsubsection{Dynamic Structure Relation Modulation}
The fixed structural prior $P_{\mathrm{r}}$ encodes relations at two dilations. At each denoising step, DSRM combines this prior with local feature similarities to weight the eight immediate neighbors of each position. In both the encoder and decoder, DSRM follows the first residual block at each of the three highest resolutions.

As shown in Fig.~\ref{fig:modulation}(c), we resize $P_{\mathrm{r}}$ by bilinear interpolation to match the resolution of the block output $F'_l$ at stage $l$. Separate $1\times1$ convolutions followed by GELU map $F'_l$ and the resized prior to $U_l$ and $B_l$, respectively. We linearly project the degradation-aware timestep embedding $\tilde{e}_t$ to $T_l^{\mathrm{r}}$ and broadcast it spatially. At each position $p$ on the current feature grid, we combine predicted directional scores with cosine similarities at the eight offsets $\Delta_k$ for $s=1$,
\begin{equation}
\begin{aligned}
c_{l,k}(p) &= \cos\!\left(U_l(p),U_l(p+\Delta_k)\right),\\
Z_l &= \psi_{\mathrm{rel}}\!\left([U_l,B_l+T_l^{\mathrm{r}}]\right),\\
\omega_{l,k}(p) &= \operatorname{softmax}_k\!\left(
Z_{l,k}(p)+\kappa_l c_{l,k}(p)\right),
\end{aligned}
\end{equation}
where $\psi_{\mathrm{rel}}$ comprises two $1\times1$ convolutions separated by GELU, and $\kappa_l$ is an unconstrained learnable scalar initialized to one. The weights are normalized across the eight directions at each position and shared across channels.
We project $F'_l$ to $V_l=\psi_{\mathrm{v}}(F'_l)$ and aggregate weighted differences between neighboring and central values,
\begin{equation}
\begin{aligned}
\Delta V_{l,k}(p) &= V_l(p+\Delta_k)-V_l(p),\\
\bar{F}_l(p) &= F'_l(p)+\psi_{\mathrm{o}}\!\left(
\sum_{k=1}^{8}\omega_{l,k}(p)\,\Delta V_{l,k}(p)\right).
\end{aligned}
\end{equation}
We use replication padding for both $U_l$ and $V_l$. The projections $\psi_{\mathrm{v}}$ and $\psi_{\mathrm{o}}$ are $1\times1$ convolutions. We zero-initialize $\psi_{\mathrm{o}}$ so that DSRM initially preserves $F'_l$.

\section{Experiments}
We evaluate the restoration performance and generalization of FA-TPGDiff through quantitative and qualitative comparisons with representative methods. Our experiments cover single-degradation, multi-degradation, composite-degradation, and cross-domain image restoration.

\subsection{Experimental Setup}
\textbf{Implementation Details.}
We train FA-TPGDiff on two NVIDIA A100 GPUs using $256\times256$ patches and AdamW~\cite{adamw} with cosine learning rate decay. In Stage~I, we jointly train the three prior extractors for 5K iterations with a batch size of 64. In Stage~II, we freeze the prior extractors and jointly optimize the conditional denoiser and global degradation projection module for 700K iterations with a batch size of 16. We set the initial learning rate to $2\times10^{-4}$ and use 100 diffusion timesteps.

\textbf{Datasets.}
For single-degradation restoration, we use the snow subset of WeatherBench~\cite{weatherbench} and Dense-Haze~\cite{densehaze} for desnowing and dehazing, respectively. In the five-task setting, we use Rain100L~\cite{rain100l}, GoPro~\cite{gopro}, and LOL-v1~\cite{lol} for deraining, motion deblurring, and low-light enhancement, respectively. For dehazing, we train on RESIDE-OTS and test on SOTS-Outdoor~\cite{sots}. For Gaussian denoising, we train on BSD400~\cite{bsd400} and WED~\cite{wed} with $\sigma\in\{15,25,50\}$ and test on CBSD68~\cite{cbsd68} at $\sigma=25$. We use AllWeatherNight~\cite{clearnight} and CDD-11~\cite{onerestore} for restoration under adverse nighttime weather conditions and composite degradations, respectively. Cross-domain experiments cover medical image exposure correction on CEC~\cite{endouic}, remote sensing image restoration on MDRS-Landsat~\cite{ada4dir}, and zero-shot underwater image enhancement on UIEB~\cite{uieb}.
\begin{table}[tb]
\setlength{\abovecaptionskip}{0pt}
\caption{Quantitative comparison of image restoration performance on the Snow~\cite{weatherbench}  dataset. The best and second-best results are indicated in bold and underlined, respectively.}
\label{tab:snow}
\centering
\setlength{\tabcolsep}{5pt}
\renewcommand{\arraystretch}{1.15}
\resizebox{\columnwidth}{!}{
\begin{tabular}{llcccc}
\toprule[1pt]
\textbf{Method} & \textbf{Venue} & \textbf{PSNR$\uparrow$} & \textbf{SSIM$\uparrow$} & \textbf{LPIPS$\downarrow$} & \textbf{CLIPIQA+$\uparrow$} \\
\midrule
TransWeather~\cite{transweather} & CVPR'22 & 20.94 & 0.758 & 0.253 & 0.3306 \\
PromptIR~\cite{promptir} & NeurIPS'23 & 21.54 & 0.777 & 0.242 & 0.3622 \\
DA-CLIP~\cite{da-clip} & ICLR'24 & 21.59 & 0.773 & 0.236 & 0.3624 \\
DiffUIR~\cite{diffuir} & CVPR'24 & 21.68 & 0.780 & 0.240 & 0.3648 \\
X-Restormer~\cite{x-restormer} & ECCV'24 & 21.57 & 0.781 & 0.250 & 0.3520 \\
AgenticIR~\cite{agenticir} & ICLR'25 & 20.35 & 0.730 & 0.283 & 0.3964 \\
FoundIR~\cite{foundir} & ICCV'25 & 21.57 & 0.779 & 0.241 & 0.3554 \\
FoundIR-v2~\cite{foundirv2} & CVPR'26 & 23.15 & 0.706 & 0.254 & 0.4496 \\
TPGDiff~\cite{tpgdiff} & ICML'26 & \secondresult{28.17} & \secondresult{0.836} & \secondresult{0.104} & \secondresult{0.4583} \\
\midrule
\rowcolor{oursgray}
\textbf{Ours} & -- & \bestresult{28.62} & \bestresult{0.848} & \bestresult{0.092} & \bestresult{0.4652} \\
\bottomrule[1pt]
\end{tabular}}
\end{table}
\begin{table}[tb]
\setlength{\abovecaptionskip}{0pt}
\caption{Quantitative comparison of image restoration performance on the Dense-Haze~\cite{densehaze} dataset. The best and second-best results are indicated in bold and underlined, respectively.}
\label{tab:dense}
\centering
\setlength{\tabcolsep}{5pt}
\renewcommand{\arraystretch}{1.15}
\resizebox{\columnwidth}{!}{
\begin{tabular}{llcccc}
\toprule[1pt]
\textbf{Method} & \textbf{Venue} & \textbf{PSNR$\uparrow$} & \textbf{SSIM$\uparrow$} & \textbf{LPIPS$\downarrow$} & \textbf{CLIPIQA+$\uparrow$} \\
\midrule
TransWeather~\cite{transweather} & CVPR'22 & 10.51 & 0.4523 & 0.7900 & 0.2060 \\
PromptIR~\cite{promptir} & NeurIPS'23 & 9.57 & 0.4333 & 0.7889 & 0.2406 \\
DA-CLIP~\cite{da-clip} & ICLR'24 & 10.94 & 0.4590 & 0.7604 & 0.2451 \\
DiffUIR~\cite{diffuir} & CVPR'24 & 9.59 & 0.4326 & 0.7994 & 0.2680 \\
X-Restormer~\cite{x-restormer} & ECCV'24 & 9.57 & 0.4295 & 0.8049 & 0.2486 \\
AgenticIR~\cite{agenticir} & ICLR'25 & 10.11 & 0.3884 & 0.7960 & 0.2595 \\
FoundIR~\cite{foundir} & ICCV'25 & 9.29 & 0.4307 & 0.7951 & 0.2522 \\
FoundIR-v2~\cite{foundirv2} & CVPR'26 & \secondresult{15.29} & \bestresult{0.5063} & \secondresult{0.4975} & 0.3672 \\
TPGDiff~\cite{tpgdiff} & ICML'26 & 14.93 & 0.4501 & 0.5220 & \secondresult{0.5302} \\
\midrule
\rowcolor{oursgray}
\textbf{Ours} & -- & \bestresult{16.22} & \secondresult{0.4777} & \bestresult{0.4949} & \bestresult{0.5514} \\
\bottomrule[1pt]
\end{tabular}}
\end{table}
\begin{table*}[tb]
\setlength{\abovecaptionskip}{0pt}
\caption{No-reference perceptual quality across five jointly trained tasks: deraining, Gaussian denoising at $\sigma=25$, dehazing, motion deblurring, and low-light enhancement. Bold and underlined values indicate the best and second-best results, respectively.}
\label{tab:five_task}
\centering
\setlength{\tabcolsep}{6pt}
\renewcommand{\arraystretch}{1.15}
\resizebox{\textwidth}{!}{
\begin{tabular}{cl*{5}{cc}}
\toprule[1pt]
& \multirow{2}{*}{\textbf{Method}} & \multicolumn{2}{c}{\textbf{Deraining}} & \multicolumn{2}{c}{\textbf{Denoising}} & \multicolumn{2}{c}{\textbf{Dehazing}} & \multicolumn{2}{c}{\textbf{Deblurring}} & \multicolumn{2}{c}{\textbf{Low-light}} \\
\cmidrule(lr){3-4}\cmidrule(lr){5-6}\cmidrule(lr){7-8}\cmidrule(lr){9-10}\cmidrule(lr){11-12}
& & MUSIQ$\uparrow$ & MANIQA$\uparrow$ & MUSIQ$\uparrow$ & MANIQA$\uparrow$ & MUSIQ$\uparrow$ & MANIQA$\uparrow$ & MUSIQ$\uparrow$ & MANIQA$\uparrow$ & MUSIQ$\uparrow$ & MANIQA$\uparrow$ \\
\midrule
\multirow{6}{*}{\rotatebox{90}{\textbf{Non-Diff.}}}
& PromptIR~\cite{promptir} & 68.00 & 0.6679 & 67.29 & 0.6295 & 65.43 & 0.6829 & 36.60 & 0.4250 & 64.76 & 0.5922 \\
& InstructIR~\cite{instructir} & 68.01 & 0.6659 & 68.35 & 0.6598 & 59.75 & 0.6622 & 38.83 & 0.4007 & 67.34 & 0.6061 \\
& AdaIR~\cite{adair} & 68.31 & 0.6720 & 67.65 & 0.6593 & 65.83 & 0.6923 & 33.41 & 0.3763 & 69.43 & 0.6309 \\
& VLU-Net~\cite{vlu-net} & 68.45 & 0.6740 & 68.38 & 0.6669 & 65.81 & 0.6920 & 32.48 & 0.3568 & 65.21 & 0.5948 \\
& DFPIR~\cite{dfpir} & 68.29 & 0.6700 & 68.06 & 0.6563 & 65.61 & 0.6898 & 36.93 & 0.3978 & 69.19 & 0.6234 \\
& DA-RCOT~\cite{da-rcot} & 68.63 & 0.6691 & 68.41 & 0.6541 & 66.12 & 0.6831 & 37.43 & 0.3645 & 70.94 & 0.6268 \\
\midrule
\multirow{6}{*}{\rotatebox{90}{\textbf{Diff.}}}
& DA-CLIP~\cite{da-clip} & 68.60 & 0.6695 & 67.88 & 0.6524 & 65.91 & 0.6896 & 36.89 & 0.4298 & 72.59 & 0.6619 \\
& DiffUIR~\cite{diffuir} & 68.40 & 0.6682 & 68.19 & 0.6383 & 64.84 & 0.6864 & 33.63 & 0.3529 & 71.13 & 0.6246 \\
& DOD~\cite{dod} & 70.49 & \bestresult{0.7104} & 69.50 & \bestresult{0.7219} & 67.99 & \bestresult{0.7115} & 37.77 & 0.4286 & 73.75 & 0.6657 \\
& UniLDiff~\cite{unildiff} & 68.69 & 0.6903 & 68.49 & 0.6700 & 66.42 & 0.6948 & 38.91 & 0.4440 & 72.77 & 0.6528 \\
& TPGDiff~\cite{tpgdiff} & \secondresult{70.57} & 0.6975 & \secondresult{69.79} & 0.6920 & \secondresult{68.28} & \secondresult{0.7014} & \bestresult{43.23} & \secondresult{0.5064} & \bestresult{73.97} & \secondresult{0.6756} \\
\rowcolor{oursgray}
& \textbf{Ours} & \bestresult{71.03} & \secondresult{0.6992} & \bestresult{70.14} & \secondresult{0.6957} & \bestresult{68.35} & 0.7010 & \secondresult{43.22} & \bestresult{0.5097} & \secondresult{73.94} & \bestresult{0.6802} \\
\bottomrule[1pt]
\end{tabular}}
\end{table*}
\begin{figure*}[!t]
    \centering
    \includegraphics[width=\linewidth]{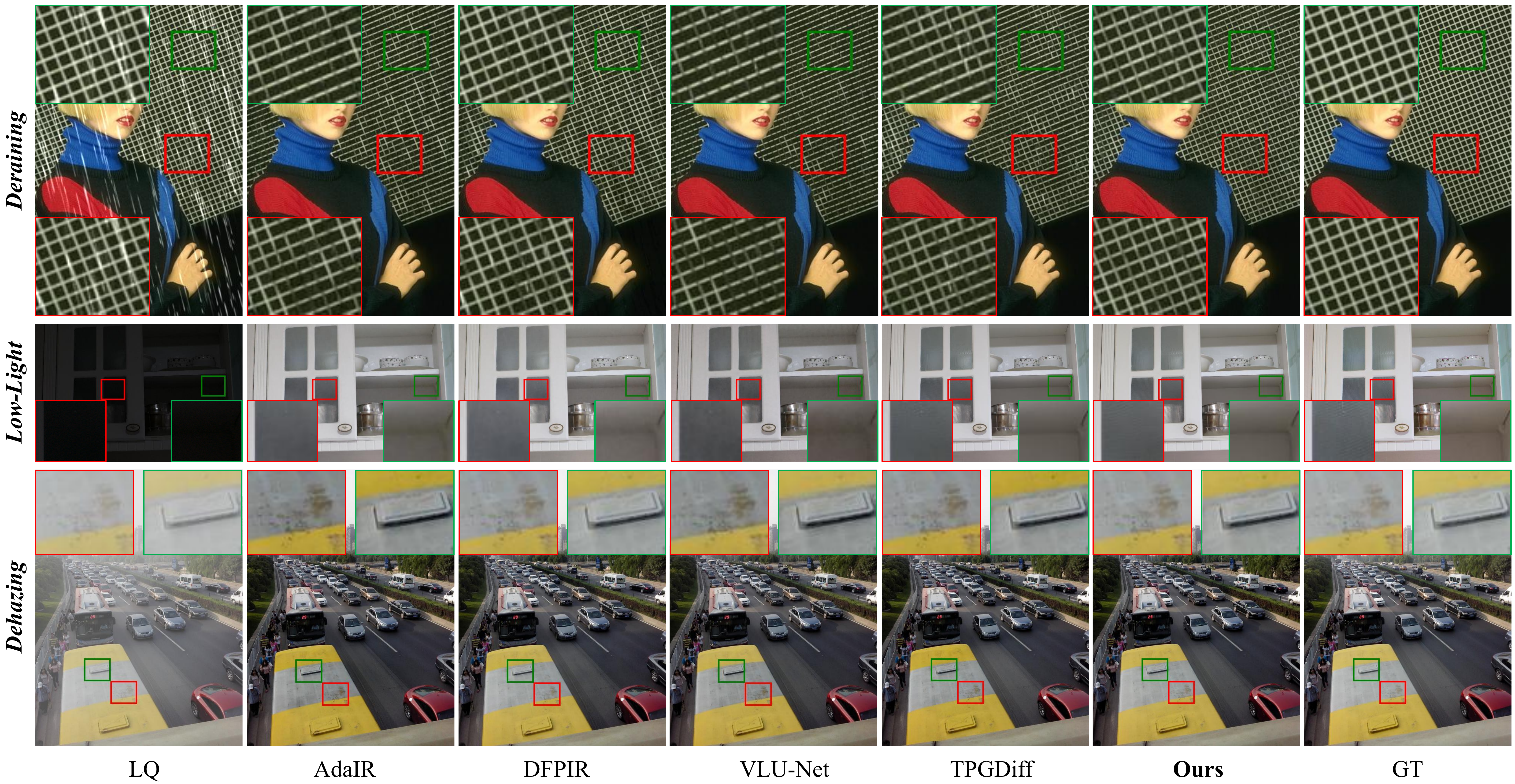}
    \caption{Visual comparisons under the five-task restoration setting, with representative results on deraining (top row), low-light enhancement (middle row), and dehazing (bottom row). Please zoom in for a better view.}
    \label{fig:five}
\end{figure*}
\begin{table*}[p]
\setlength{\abovecaptionskip}{0pt}
\caption{Quantitative comparison of weather image restoration performance on the AllWeatherNight~\cite{clearnight} synthetic test subset. The best and second-best results are indicated in bold and underlined, respectively.}
\label{tab:night}
\centering
\setlength{\tabcolsep}{3.5pt}
\renewcommand{\arraystretch}{1.15}
\resizebox{\textwidth}{!}{
\begin{tabular}{l*{7}{cc}}
\toprule[1pt]
\multirow{3}{*}{\textbf{Method}} & \multicolumn{4}{c}{\textbf{Composite Degradation}} & \multicolumn{10}{c}{\textbf{Single-Degradation}} \\
\cmidrule(lr){2-5}\cmidrule(lr){6-15}
& \multicolumn{2}{c}{\textbf{Rain Scene}} & \multicolumn{2}{c}{\textbf{Snow Scene}} & \multicolumn{2}{c}{\textbf{Haze}} & \multicolumn{2}{c}{\textbf{Rain Streak}} & \multicolumn{2}{c}{\textbf{Raindrop}} & \multicolumn{2}{c}{\textbf{Snow}} & \multicolumn{2}{c}{\textbf{Flare}} \\
\cmidrule(lr){2-3}\cmidrule(lr){4-5}\cmidrule(lr){6-7}\cmidrule(lr){8-9}\cmidrule(lr){10-11}\cmidrule(lr){12-13}\cmidrule(lr){14-15}
& PSNR$\uparrow$ & SSIM$\uparrow$ & PSNR$\uparrow$ & SSIM$\uparrow$ & PSNR$\uparrow$ & SSIM$\uparrow$ & PSNR$\uparrow$ & SSIM$\uparrow$ & PSNR$\uparrow$ & SSIM$\uparrow$ & PSNR$\uparrow$ & SSIM$\uparrow$ & PSNR$\uparrow$ & SSIM$\uparrow$ \\
\midrule
TKL~\cite{tkl} & 29.0919 & 0.8769 & 26.2657 & 0.8456 & 31.6136 & 0.9401 & 30.4227 & 0.8844 & 32.5573 & 0.9561 & 31.0471 & 0.9247 & 36.7239 & 0.9741 \\
FSDGN~\cite{fsdgn} & 29.9850 & 0.8730 & 28.0147 & 0.8474 & 34.1807 & 0.9378 & 31.3309 & 0.8851 & 33.9535 & 0.9638 & 31.9022 & 0.9288 & 38.7223 & 0.9798 \\
WeatherDiff~\cite{weatherdiff} & 29.7631 & 0.8936 & 27.1109 & 0.8537 & 30.5020 & 0.9256 & 33.3630 & \secondresult{0.9352} & \secondresult{35.9385} & \secondresult{0.9726} & 33.6573 & 0.9488 & 40.2057 & 0.9826 \\
WGWSNet~\cite{wgwsnet} & 30.5811 & 0.8961 & 27.9023 & 0.8658 & 31.6132 & 0.9181 & 32.8077 & 0.9221 & 34.3616 & 0.9554 & 32.1325 & 0.9196 & 32.1085 & 0.9017 \\
RLP~\cite{rlp} & 21.2180 & 0.6641 & 19.3059 & 0.6124 & 18.6348 & 0.6379 & 31.1586 & 0.8867 & 32.4204 & 0.9322 & 31.5645 & 0.9101 & 34.7658 & 0.9451 \\
RAMiT~\cite{ramit} & 30.4565 & 0.9106 & 29.1169 & 0.8889 & 36.4414 & \secondresult{0.9738} & 31.9433 & 0.9204 & 33.8452 & 0.9632 & 32.8934 & 0.9491 & \secondresult{43.0080} & \secondresult{0.9934} \\
DiffUIR~\cite{diffuir} & 27.6676 & 0.8040 & 25.8151 & 0.7892 & 28.4763 & 0.8341 & 30.2547 & 0.8624 & 29.6778 & 0.8740 & 26.9833 & 0.8055 & 31.2789 & 0.8816 \\
DEA-Net~\cite{deanet} & 31.4244 & 0.9202 & 29.2500 & 0.8956 & 35.8174 & 0.9612 & 32.7631 & 0.9285 & 34.8406 & 0.9704 & 33.5811 & 0.9493 & 38.6533 & 0.9807 \\
AWRaCLe~\cite{awracle} & 31.5392 & 0.9210 & 29.4270 & 0.8738 & 36.4315 & 0.9599 & 33.1078 & 0.9317 & 35.2985 & 0.9686 & 33.6716 & 0.9532 & 40.1014 & 0.9836 \\
ClearNight~\cite{clearnight} & \secondresult{32.5937} & \secondresult{0.9223} & \secondresult{30.6464} & \secondresult{0.9041} & \secondresult{36.4655} & 0.9621 & \bestresult{33.6238} & 0.9331 & 35.4282 & 0.9723 & \secondresult{33.9747} & \secondresult{0.9539} & 38.7707 & 0.9838 \\
\midrule
\rowcolor{oursgray}
\textbf{Ours} & \bestresult{33.2761} & \bestresult{0.9308} & \bestresult{31.3012} & \bestresult{0.9113} & \bestresult{40.6667} & \bestresult{0.9809} & \secondresult{33.5282} & \bestresult{0.9386} & \bestresult{38.3160} & \bestresult{0.9865} & \bestresult{35.4379} & \bestresult{0.9623} & \bestresult{46.5297} & \bestresult{0.9962} \\
\bottomrule[1pt]
\end{tabular}}
\par\smallskip
{\raggedright\footnotesize
\textit{Note:} All results except ours are taken from ClearNight~\cite{clearnight}.\par}
\end{table*}
%

\subsection{Comparison with State-of-the-Art Methods}

\paragraph{Single-Degradation Image Restoration}
Tables~\ref{tab:snow} and~\ref{tab:dense} present quantitative comparisons on the WeatherBench snow subset and Dense-Haze, respectively. FA-TPGDiff ranks first across all desnowing metrics and achieves the best PSNR, LPIPS, and CLIPIQA+ scores for dehazing. Compared with TPGDiff, FA-TPGDiff improves PSNR by 0.45~dB on WeatherBench and 1.29~dB on Dense-Haze, with corresponding LPIPS reductions of 11.54\% and 5.19\%, indicating gains in both reconstruction fidelity and perceptual quality.

\paragraph{Multi-Degradation Image Restoration}
Following prior work~\cite{dod,unildiff}, we evaluate perceptual quality in the five-task setting using MUSIQ and MANIQA. As shown in Table~\ref{tab:five_task}, FA-TPGDiff achieves the highest MUSIQ scores for deraining, denoising, and dehazing, and the highest MANIQA scores for deblurring and low-light enhancement. Fig.~\ref{fig:five} presents representative visual comparisons for deraining, low-light enhancement, and dehazing.
\begin{figure*}[p]
    \centering
    \includegraphics[width=\linewidth]{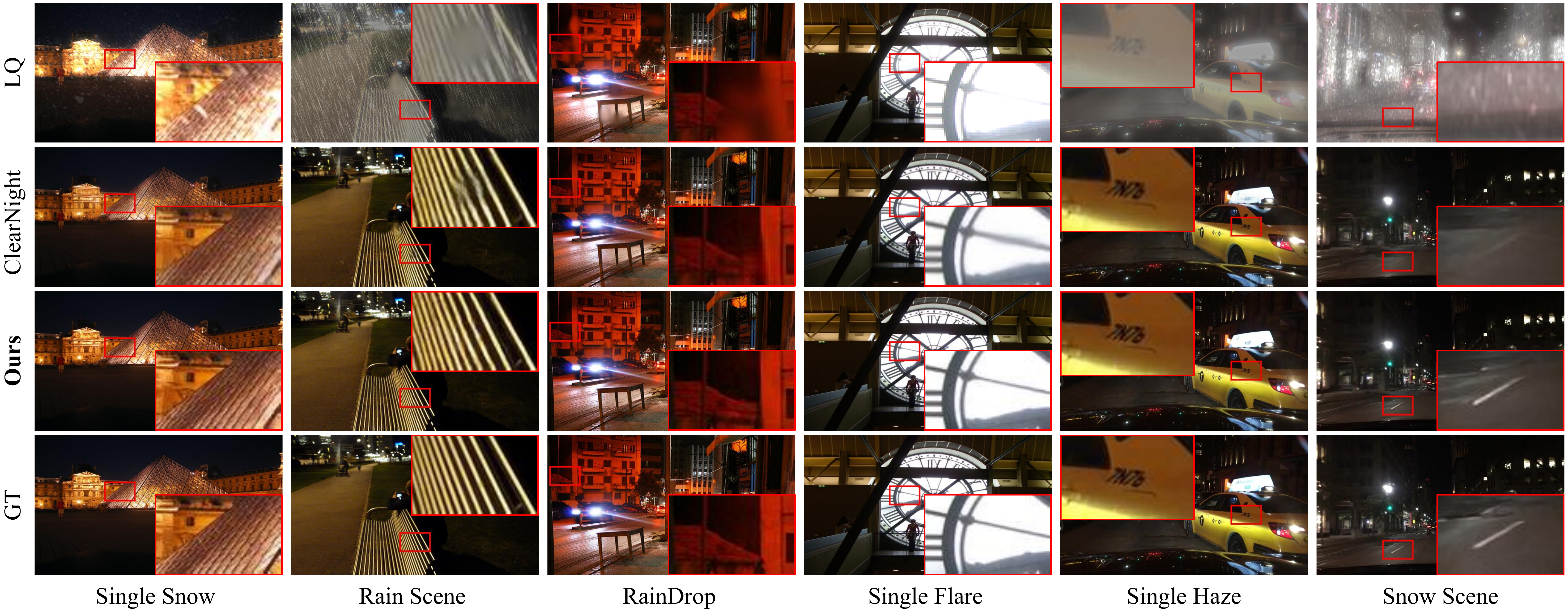}
    \caption{Visual comparisons of nighttime weather image restoration on the AllWeatherNight~\cite{clearnight} dataset under various single and composite degradation conditions. Please zoom in for a better view.}
    \label{fig:night}
\end{figure*}
\begin{table*}[tb]
\setlength{\abovecaptionskip}{0pt}
\caption{No-reference perceptual quality under the seven composite degradation conditions in CDD-11~\cite{onerestore}. Bold and underlined values indicate the best and second-best results, respectively.}
\label{tab:composite}
\centering
\setlength{\tabcolsep}{3.5pt}
\renewcommand{\arraystretch}{1.15}
\resizebox{\textwidth}{!}{
\begin{tabular}{l*{7}{cc}}
\toprule[1pt]
\textbf{Method} & \multicolumn{2}{c}{\textbf{H+R}} & \multicolumn{2}{c}{\textbf{H+S}} & \multicolumn{2}{c}{\textbf{L+H}} & \multicolumn{2}{c}{\textbf{L+R}} & \multicolumn{2}{c}{\textbf{L+S}} & \multicolumn{2}{c}{\textbf{L+H+R}} & \multicolumn{2}{c}{\textbf{L+H+S}} \\
\cmidrule(lr){2-3}\cmidrule(lr){4-5}\cmidrule(lr){6-7}\cmidrule(lr){8-9}\cmidrule(lr){10-11}\cmidrule(lr){12-13}\cmidrule(lr){14-15}
& MUSIQ$\uparrow$ & MANIQA$\uparrow$ & MUSIQ$\uparrow$ & MANIQA$\uparrow$ & MUSIQ$\uparrow$ & MANIQA$\uparrow$ & MUSIQ$\uparrow$ & MANIQA$\uparrow$ & MUSIQ$\uparrow$ & MANIQA$\uparrow$ & MUSIQ$\uparrow$ & MANIQA$\uparrow$ & MUSIQ$\uparrow$ & MANIQA$\uparrow$ \\
\midrule
AirNet$^{\dagger}$~\cite{airnet} & 70.390 & 0.5734 & 69.009 & 0.5973 & 62.248 & 0.5213 & 57.503 & 0.4508 & 58.651 & 0.4886 & 59.408 & 0.4600 & 60.012 & 0.4934 \\
Restormer$^{\dagger}$~\cite{restormer} & 70.544 & 0.6288 & 70.286 & 0.6361 & 66.587 & 0.5749 & 65.670 & 0.5573 & 65.302 & 0.5452 & 64.762 & 0.5492 & 64.950 & 0.5418 \\
PromptIR$^{\dagger}$~\cite{promptir} & 70.145 & 0.6177 & 69.581 & 0.6270 & 63.474 & 0.5366 & 62.371 & 0.5085 & 61.937 & 0.5149 & 60.725 & 0.5017 & 61.070 & 0.5047 \\
TransWeather$^{\dagger}$~\cite{transweather} & 68.030 & 0.5905 & 68.195 & 0.5934 & 46.752 & 0.5005 & 45.185 & 0.4806 & 46.036 & 0.4741 & 44.504 & 0.4705 & 46.367 & 0.4713 \\
WeatherDiff$^{\dagger}$~\cite{weatherdiff} & 67.532 & 0.6107 & 67.238 & 0.6105 & 65.825 & 0.5915 & 64.333 & 0.5805 & 63.851 & 0.5763 & 64.388 & 0.5766 & 64.330 & 0.5750 \\
WGWSNet$^{\dagger}$~\cite{wgwsnet} & 70.685 & \secondresult{0.6505} & 70.722 & \secondresult{0.6524} & 68.228 & \secondresult{0.6216} & 67.643 & \secondresult{0.6184} & 67.387 & \secondresult{0.6111} & 67.421 & \secondresult{0.6106} & 67.668 & \secondresult{0.6137} \\
OneRestore$^{\dagger}$~\cite{onerestore} & 70.498 & 0.6486 & 70.596 & 0.6487 & 67.010 & 0.6055 & 66.514 & 0.6005 & 66.453 & 0.5940 & 65.836 & 0.5931 & 66.716 & 0.5917 \\
BioIR$^{\ddagger}$~\cite{bioir} & \bestresult{70.758} & 0.6473 & \bestresult{70.784} & 0.6508 & 68.125 & 0.5961 & 67.395 & 0.5869 & 67.408 & 0.5797 & 67.018 & 0.5814 & 67.722 & 0.5777 \\
VIVNet$^{\ddagger}$~\cite{vivnet} & \secondresult{70.749} & 0.6480 & \secondresult{70.781} & 0.6508 & \secondresult{68.513} & 0.6038 & \secondresult{67.857} & 0.5954 & \secondresult{67.900} & 0.5882 & \secondresult{67.482} & 0.5906 & \secondresult{68.079} & 0.5872 \\
MIRAGE$^{\ddagger}$~\cite{mirage} & 70.725 & 0.6468 & 70.677 & 0.6468 & 67.300 & 0.5944 & 66.758 & 0.5937 & 66.700 & 0.5852 & 65.911 & 0.5807 & 66.595 & 0.5753 \\
\midrule
\rowcolor{oursgray}
\textbf{Ours} & 70.394 & \bestresult{0.6532} & 70.426 & \bestresult{0.6537} & \bestresult{69.932} & \bestresult{0.6444} & \bestresult{69.624} & \bestresult{0.6390} & \bestresult{69.266} & \bestresult{0.6363} & \bestresult{69.410} & \bestresult{0.6376} & \bestresult{69.366} & \bestresult{0.6381} \\
\bottomrule[1pt]
\end{tabular}}
\vspace{2pt}
\parbox{\textwidth}{\footnotesize
\textit{Note:} H, R, S, and L denote haze, rain, snow, and low light, respectively. For methods marked with $^{\dagger}$, we compute scores from restored images provided by OneRestore. For those marked with $^{\ddagger}$, we use images provided by the respective authors.
}
\end{table*}

\paragraph{All-Weather Image Restoration}
We evaluate FA-TPGDiff on AllWeatherNight across two composite-degradation scenarios and five single-degradation tasks. As shown in Table~\ref{tab:night}, FA-TPGDiff outperforms ClearNight in both composite scenarios, with PSNR gains of 0.68~dB in rainy scenes and 0.65~dB in snowy scenes. For single degradations, its PSNR exceeds the second-best score by 4.20~dB for dehazing and 3.52~dB for flare removal. Fig.~\ref{fig:night} presents visual comparisons across nighttime weather conditions. In the snowy scene with composite degradations, FA-TPGDiff recovers more of the obscured road markings than ClearNight while preserving natural nighttime illumination.
 \begin{figure*}[p]
    \centering
    \includegraphics[width=\linewidth]{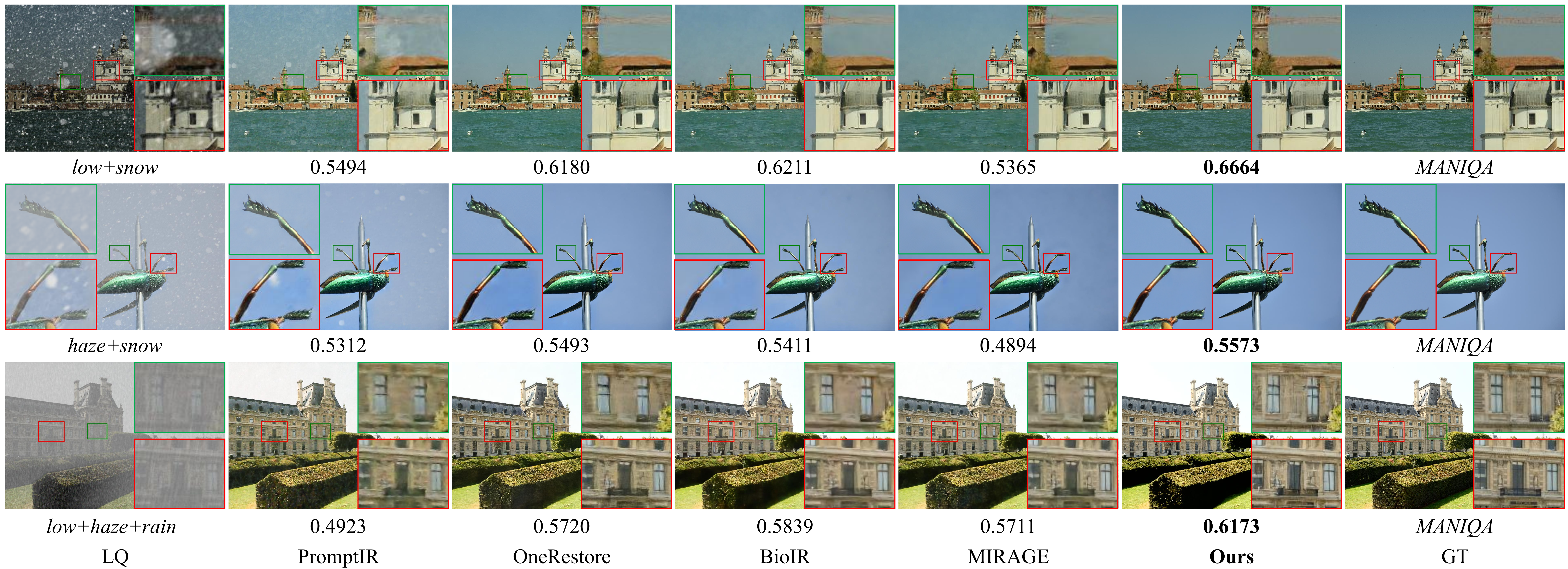}
    \caption{Visual comparisons on CDD-11~\cite{onerestore}. From top to bottom, the rows show low light and snow, haze and snow, and low light combined with haze and rain. Numbers below the restored images are MANIQA scores. Please zoom in for a better view.}
    \label{fig:cdd11_visual}
\end{figure*}

\paragraph{Composite Degradation Image Restoration}
Overlapping degradations make it even more difficult to characterize degradation effects while maintaining consistent content representations. To complement the evaluation of reconstruction fidelity on AllWeatherNight, we assess perceptual quality on CDD-11 using two no-reference metrics, MUSIQ and MANIQA. Both training stages and testing cover all 11 degradation conditions, but we report results only for composite degradations. As shown in Table~\ref{tab:composite}, FA-TPGDiff achieves high perceptual quality under composite degradations, particularly when low light coincides with other degradations. Its MUSIQ scores exceed those of VIVNet by 1.93 and 1.29 points under L+H+R and L+H+S, respectively. As shown in the first and third rows of Fig.~\ref{fig:cdd11_visual}, FA-TPGDiff improves visibility while preserving building contours and local textures around window frames.

\begin{figure}[!t]
    \centering
    \includegraphics[width=\linewidth]{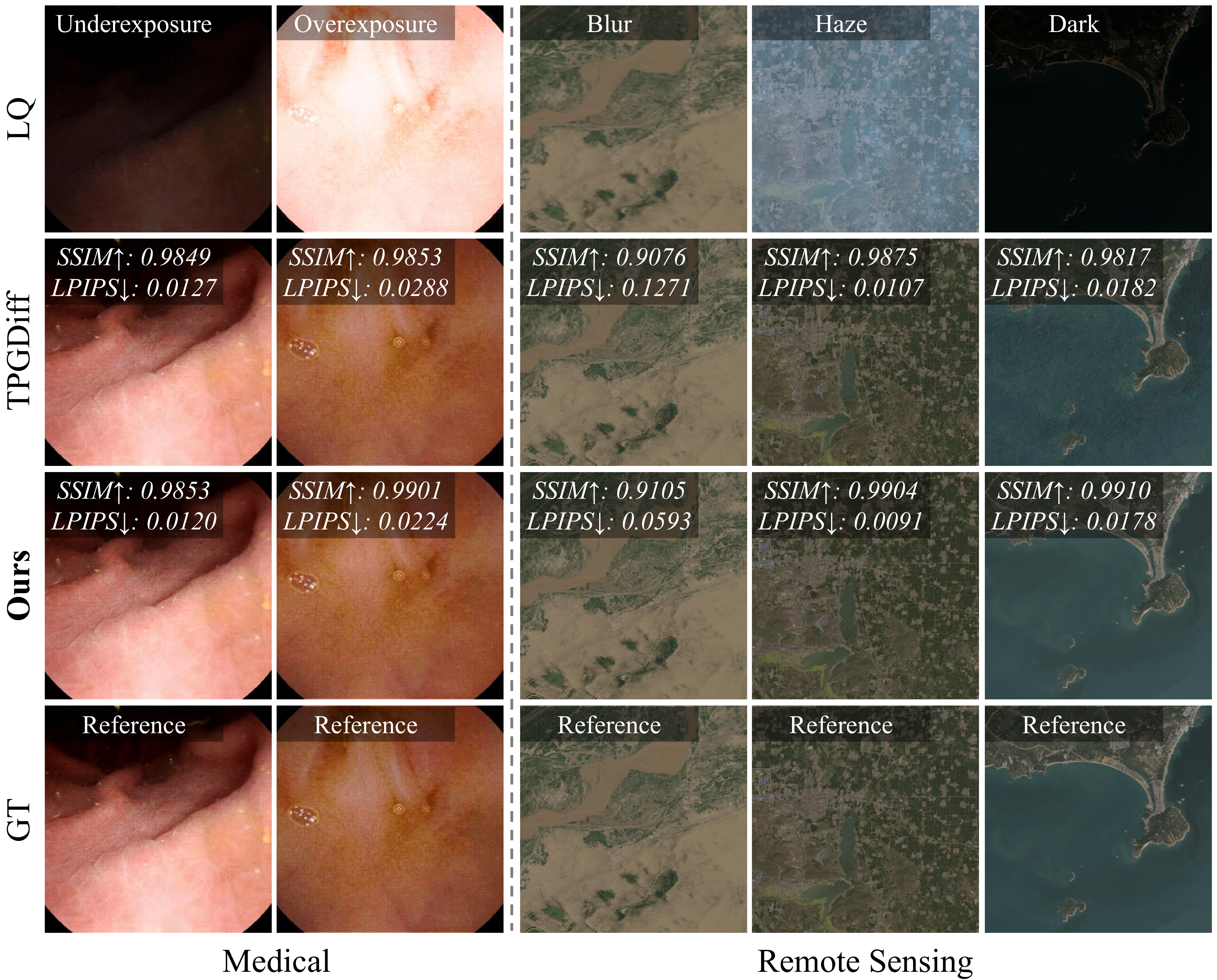}
    \caption{Cross-domain restoration results under various degradations. The left and right panels show medical and remote sensing images, respectively.}
    \label{fig:cross}
\end{figure}

\paragraph{Cross-Domain Image Restoration}
To assess the applicability of FA-TPGDiff across domains, we train separate models on CEC for medical image exposure correction and on MDRS-Landsat for remote sensing image restoration. As shown in Table~\ref{tab:medical-cec}, FA-TPGDiff outperforms all competing methods on CEC in PSNR, SSIM, and LPIPS. Compared with TPGDiff, it improves PSNR by 0.64~dB and reduces LPIPS from 0.0195 to 0.0169. As shown in Table~\ref{tab:mdrs_comparison}, FA-TPGDiff reduces the mean LPIPS on MDRS-Landsat from 0.0583 to 0.0544 compared with TPGDiff, with the largest improvement observed in deblurring. Fig.~\ref{fig:cross} illustrates the ability of FA-TPGDiff to preserve tissue structures in medical images and spatial details in remote sensing images.

\paragraph{Zero-Shot Image Restoration}
Underwater images often exhibit multiple degradations, including color casts, reduced contrast, and blurred details. To further assess generalization to an unseen imaging domain, we follow the protocol of MIRAGE~\cite{mirage} and evaluate FA-TPGDiff on UIEB~\cite{uieb} for zero-shot underwater image enhancement. We directly apply the five-task model to UIEB without training or fine-tuning on underwater images. As shown in Table~\ref{tab:underwater}, FA-TPGDiff achieves a PSNR of 17.37~dB, outperforming all competing methods.
\begin{table*}[tb]
\setlength{\abovecaptionskip}{0pt}
\caption{Quantitative comparison of image restoration performance on the CEC~\cite{endouic} dataset. The best and second-best results are indicated in bold and underlined, respectively.}
\label{tab:medical-cec}
\centering
\setlength{\tabcolsep}{4pt}
\renewcommand{\arraystretch}{1.2}
\resizebox{\textwidth}{!}{
\begin{tabular}{l*{11}{c}>{\columncolor{oursgray}}c}
\toprule[1pt]
\textbf{Metric} & PromptIR~\cite{promptir} & LightDiff~\cite{lightdiff} & EndoUIC~\cite{endouic} & LLCaps~\cite{llcaps} & Diff-LOL~\cite{diff-lol} & LA-Net~\cite{lanet} & AMIR~\cite{amir} & MoCE-IR~\cite{moceir} & DFPIR~\cite{dfpir} & EndoIR~\cite{endoir} & TPGDiff~\cite{tpgdiff} & \textbf{Ours} \\
\midrule
PSNR$\uparrow$ & 28.27 & 29.23 & 26.39 & 27.55 & 28.07 & 15.86 & 32.27 & 29.44 & 26.34 & 32.65 & \secondresult{36.11} & \bestresult{36.75} \\
SSIM$\uparrow$ & 0.8314 & 0.9614 & 0.9564 & 0.8595 & 0.9613 & 0.6640 & 0.9643 & 0.9327 & 0.8417 & 0.9698 & \secondresult{0.9797} & \bestresult{0.9843} \\
LPIPS$\downarrow$ & 0.0717 & 0.0752 & 0.1079 & 0.2366 & 0.0883 & 0.4233 & 0.0512 & 0.1257 & 0.0795 & 0.0481 & \secondresult{0.0195} & \bestresult{0.0169} \\
\bottomrule[1pt]
\end{tabular}}
\end{table*}
\begin{table}[tb]
\setlength{\abovecaptionskip}{0pt}
\caption{LPIPS scores across four degradation types on MDRS-Landsat~\cite{ada4dir}. Lower scores are better. $^{*}$ denotes remote-sensing-specific methods.}
\label{tab:mdrs_comparison}
\centering
\setlength{\tabcolsep}{5pt}
\renewcommand{\arraystretch}{1.15}
\resizebox{\columnwidth}{!}{
\begin{tabular}{llccccc}
\toprule[1pt]
\textbf{Method} & \textbf{Venue} & \textbf{Haze} & \textbf{Blur} & \textbf{Noise} & \textbf{Dark} & \textbf{Average} \\
\midrule
NAFNet~\cite{nafnet} & ECCV'22 & 0.0417 & 0.3194 & 0.1872 & 0.0542 & 0.1506 \\
Restormer~\cite{restormer} & CVPR'22 & 0.0124 & 0.2099 & 0.1356 & 0.0110 & 0.0922 \\
DGUNet~\cite{dgunet} & CVPR'22 & 0.0713 & 0.3405 & 0.2491 & 0.1339 & 0.1987 \\
\midrule
TransWeather~\cite{transweather} & CVPR'22 & 0.0241 & 0.2868 & 0.1530 & 0.0193 & 0.1208 \\
AirNet~\cite{airnet} & CVPR'22 & 0.0641 & 0.3244 & 0.1918 & 0.0569 & 0.1593 \\
PromptIR~\cite{promptir} & NeurIPS'23 & \bestresult{0.0084} & 0.1557 & \secondresult{0.1029} & 0.0084 & 0.0689 \\
IDR~\cite{idr} & CVPR'23 & 0.0087 & 0.1498 & 0.1091 & 0.0096 & 0.0693 \\
SRResNet-AP~\cite{adaprompt} & arXiv'24 & 0.0186 & 0.2273 & 0.1375 & 0.0165 & 0.1000 \\
Restormer-AP~\cite{adaprompt} & arXiv'24 & 0.0098 & 0.1800 & 0.1239 & 0.0102 & 0.0810 \\
Uformer-AP~\cite{adaprompt} & arXiv'24 & 0.0107 & 0.2342 & 0.1334 & 0.0069 & 0.0963 \\
Ada4DIR$^{*}$~\cite{ada4dir} & IF'25 & 0.0119 & 0.2218 & 0.1461 & 0.0107 & 0.0976 \\
PhyDAE$^{*}$~\cite{phydae} & TGRS'26 & 0.0227 & 0.1487 & \bestresult{0.0991} & 0.0121 & 0.0707 \\
TPGDiff~\cite{tpgdiff} & ICML'26 & 0.0098 & \secondresult{0.0904} & 0.1284 & \secondresult{0.0046} & \secondresult{0.0583} \\
\midrule
\rowcolor{oursgray}
\textbf{Ours} & -- & \secondresult{0.0086} & \bestresult{0.0762} & 0.1283 & \bestresult{0.0044} & \bestresult{0.0544} \\
\bottomrule[1pt]
\end{tabular}}
\end{table}
\begin{table}[t]
\centering
\caption{Quantitative comparison of zero-shot underwater image restoration on the UIEB~\cite{uieb} dataset.}
\label{tab:underwater}
\setlength{\tabcolsep}{5pt}
\renewcommand{\arraystretch}{1.0}
\begin{tabular}{llcc}
\toprule
\textbf{Method} & \textbf{Venue} & \textbf{PSNR}$\uparrow$ & \textbf{SSIM}$\uparrow$ \\
\midrule
SwinIR~\cite{swinir} & ICCVW'21 & 15.31 & 0.740 \\
NAFNet~\cite{nafnet} & ECCV'22 & 15.42 & 0.744 \\
Restormer~\cite{restormer} & CVPR'22 & 15.46 & 0.745 \\
\midrule
AirNet~\cite{airnet} & CVPR'22 & 15.46 & 0.745 \\
IDR~\cite{idr} & CVPR'23 & 15.58 & 0.762 \\
PromptIR~\cite{promptir} & NeurIPS'23 & 15.48 & 0.748 \\
MoCE-IR~\cite{moceir} & CVPR'25 & 15.91 & 0.765 \\
MIRAGE~\cite{mirage} & ICLR'26 & 17.29 & \bestresult{0.773} \\
TPGDiff~\cite{tpgdiff} & ICML'26 & \secondresult{17.33} & 0.768 \\
\midrule
\rowcolor{oursgray}
\textbf{Ours} & -- & \bestresult{17.37} & \secondresult{0.772} \\
\bottomrule
\end{tabular}
\end{table}
\begin{table}[t]
\caption{Ablation study of fine-grained prior learning (FPL) and adaptive prior modulation (APM) in FA-TPGDiff.}
\label{tab:fpl_apm}
\centering
\renewcommand{\arraystretch}{1.1}
\begin{tabular}{l|cccccc}
\toprule[1pt]
\textbf{Method} & \textbf{FPL} & \textbf{APM} & \textbf{PSNR}$\uparrow$ & \textbf{SSIM}$\uparrow$ & \textbf{LPIPS}$\downarrow$ & \textbf{DISTS}$\downarrow$ \\
\hline
Base & \ding{55} & \ding{55} & 28.73 & 0.8946 & 0.0747 & 0.0537 \\
V1   & \ding{51} & \ding{55} & 30.41 & 0.9165 & 0.0486 & 0.0396 \\
V2   & \ding{55} & \ding{51} & 30.28 & 0.8926 & 0.0745 & 0.0519 \\
\midrule
Ours & \ding{51} & \ding{51} & \textbf{31.11} & \textbf{0.9173} & \textbf{0.0473} & \textbf{0.0379} \\
\bottomrule[1pt]
\end{tabular}
\end{table}
\begin{table}[t]
\setlength{\abovecaptionskip}{0pt}
\caption{Ablation study on individual components of fine-grained prior learning.}
\label{tab:fine_grained}
\centering
\setlength{\tabcolsep}{5pt}
\renewcommand{\arraystretch}{1.15}
\begin{tabular}{lcccc}
\toprule[1pt]
\textbf{Setting} & \textbf{PSNR$\uparrow$} & \textbf{SSIM$\uparrow$} & \textbf{LPIPS$\downarrow$} & \textbf{DISTS$\downarrow$} \\
\midrule
w/o Multi-Frequency & 31.06 & 0.9170 & 0.0476 & 0.0381 \\
w/o Global Distillation & 30.98 & 0.9167 & 0.0484 & 0.0385 \\
w/o Local Distillation & 31.03 & 0.9171 & 0.0478 & 0.0381 \\
w/o Multi-Scale Relations & 30.83 & 0.9171 & 0.0475 & 0.0386 \\
\midrule
\textbf{Ours} & \textbf{31.11} & \textbf{0.9173} & \textbf{0.0473} & \textbf{0.0379} \\
\bottomrule[1pt]
\end{tabular}
\end{table}
\begin{table}[t]
\centering
\caption{Ablation of prior modulation. \protect\ding{51} denotes the proposed adaptive modulation and \protect\ding{55} denotes its counterpart without restoration-state-dependent modulation.}
\label{tab:apm}
\setlength{\tabcolsep}{3pt}
\renewcommand{\arraystretch}{1.0}
\begin{tabular}{ccc|cccc}
\toprule
\textbf{DAM} & \textbf{SGAM} & \textbf{DSRM} & \textbf{PSNR}$\uparrow$ & \textbf{SSIM}$\uparrow$ & \textbf{LPIPS}$\downarrow$ & \textbf{DISTS}$\downarrow$ \\
\midrule
\ding{55} & \ding{51} & \ding{51} & 30.96 & 0.9170 & 0.0476 & 0.0382 \\
\ding{51} & \ding{55} & \ding{51} & 30.99 & 0.9171 & 0.0477 & 0.0382 \\
\ding{51} & \ding{51} & \ding{55} & 30.85 & 0.9166 & 0.0486 & 0.0389 \\
\midrule
\ding{51} & \ding{51} & \ding{51} & \textbf{31.11} & \textbf{0.9173} & \textbf{0.0473} & \textbf{0.0379} \\
\bottomrule
\end{tabular}
\end{table}
\begin{table}[!t]
\centering
\caption{Ablation study on the contributions of degradation, semantic, and structural priors.}
\label{tab:triple_prior}
\setlength{\tabcolsep}{5pt}
\renewcommand{\arraystretch}{1.0}
\begin{tabular}{lcccc}
\toprule
\textbf{Method} & \textbf{PSNR}$\uparrow$ & \textbf{SSIM}$\uparrow$ & \textbf{LPIPS}$\downarrow$ & \textbf{DISTS}$\downarrow$ \\
\midrule
w/o Deg. & 30.92 & 0.9130 & 0.0477 & 0.0383 \\
w/o Sem. & 31.00 & 0.9077 & 0.0476 & 0.0382 \\
w/o Str. & 30.88 & 0.9129 & 0.0479 & 0.0386 \\
\midrule
\textbf{Ours}     & \textbf{31.11} & \textbf{0.9173} & \textbf{0.0473} & \textbf{0.0379} \\
\bottomrule
\end{tabular}
\end{table}

\subsection{Ablation Studies}
Unless otherwise specified, we train each variant jointly on the four single-degradation subsets of CDD-11~\cite{onerestore}, covering rain, snow, haze, and low light. Stage~II training lasts 200K iterations. 

\begin{figure}[!b]
    \centering
    \includegraphics[width=\columnwidth]{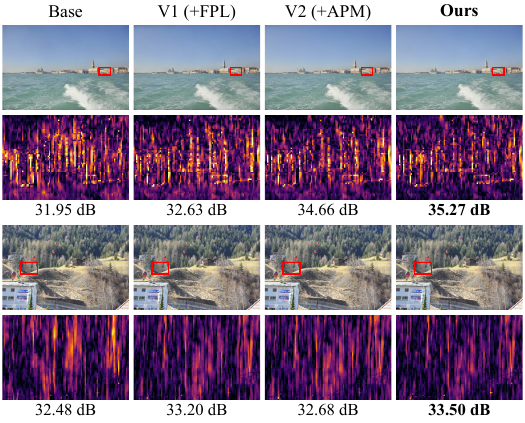}
    \caption{Deraining results for two examples. In each pair of rows, restored images appear above the RGB-averaged absolute error maps for the red boxes. Values below the maps report full-image PSNR.}
    \label{fig:rain_fpl_apm}
\end{figure}

\paragraph{Effectiveness of Overall Framework}
We use our conference model TPGDiff as the baseline, introducing FPL alone in V1 and APM alone in V2. As shown in Table~\ref{tab:fpl_apm}, V1 improves all four metrics, increasing PSNR from 28.73 to 30.41 dB and reducing LPIPS from 0.0747 to 0.0486. V2 increases PSNR to 30.28 dB but slightly decreases SSIM relative to the baseline. Combining FPL and APM yields the best results across all four metrics, demonstrating their complementary contributions. As shown in Fig.~\ref{fig:rain_fpl_apm}, FA-TPGDiff achieves the highest full-image PSNR in both deraining examples, reaching 35.27 and 33.50 dB, respectively, while reducing reconstruction errors in the highlighted regions.

\paragraph{Effectiveness of Fine-Grained Prior Learning}
We keep APM unchanged and examine the contribution of each FPL component to restoration performance. As shown in Table~\ref{tab:fine_grained}, removing multiband statistical supervision from the degradation branch reduces PSNR by 0.05~dB. Removing global or local semantic distillation reduces PSNR by 0.13 and 0.08~dB, respectively. Restricting neighborhood relations to a single scale yields the largest PSNR drop of 0.28~dB. All four ablations decrease SSIM and increase both LPIPS and DISTS, indicating that fine-grained prior learning in each of the three branches contributes to better restoration quality.

\paragraph{Effectiveness of Adaptive Prior Modulation}
We retain all three fine-grained priors and replace one adaptive mechanism at a time. In DAM, we preserve global timestep conditioning but remove local gating, deriving local affine parameters solely from the degradation prior. In SGAM, we retain local cross-attention and fuse global and local semantic responses using two learnable weights. In DSRM, we aggregate neighborhood differences using eight learnable directional weights and then apply a spatial gate derived from the structural prior. As shown in Table~\ref{tab:apm}, these substitutions reduce PSNR by 0.15, 0.12, and 0.26~dB, respectively, suggesting that adapting prior guidance to the evolving restoration state improves image reconstruction quality.

\paragraph{Effectiveness of Triple-Prior Guidance}
Keeping Stage~I unchanged, we remove one prior and its corresponding modulation module at a time in Stage~II. As shown in Table~\ref{tab:triple_prior}, removing degradation, semantic, and structural guidance individually reduces PSNR by 0.19, 0.11, and 0.23~dB, respectively. The full model outperforms every two-prior variant across all four metrics, indicating that each guidance pathway provides additional benefits for image restoration.
\begin{figure}[!b]
    \centering
    \includegraphics[width=\linewidth]{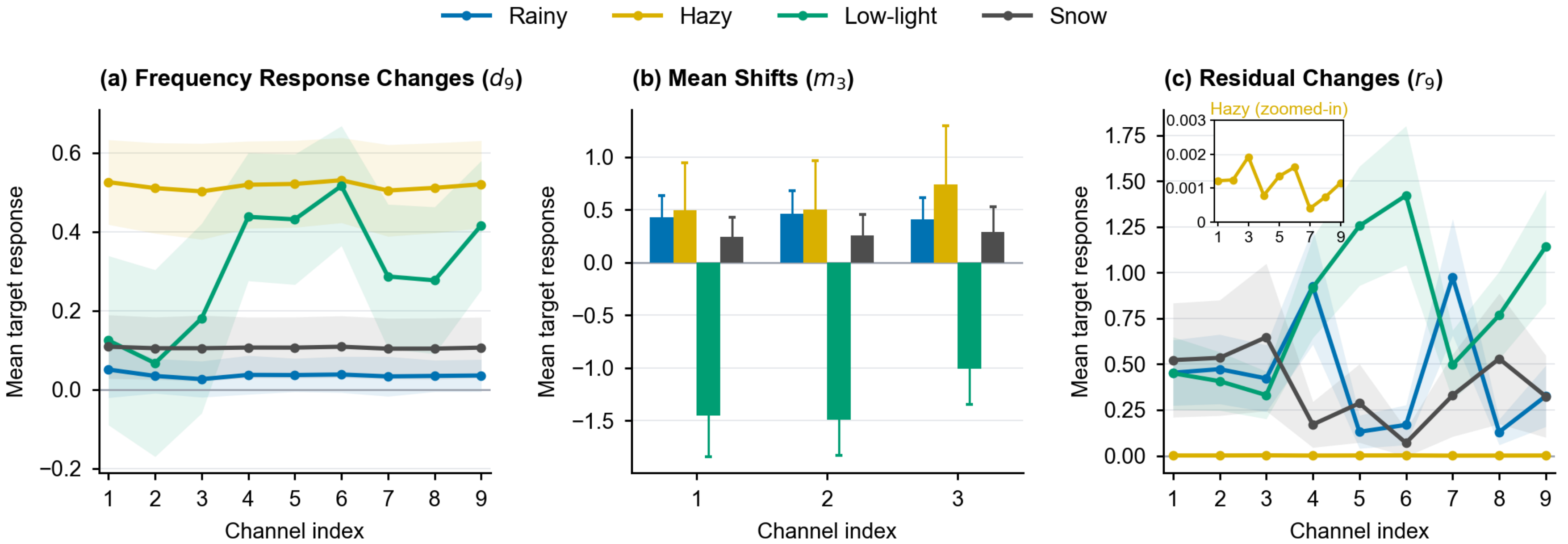}
    \caption{Multiband supervision signals in MDEL computed from 200 clean-degraded image pairs per degradation type. (a) Response changes. (b) Mean shifts in low-frequency RGB channels. (c) Residual variations.}
    \label{fig:degradation_prior}
\end{figure}
\begin{table}[t]
\centering
\caption{Computational complexity and inference latency of diffusion-based image restoration methods.}
\label{tab:computational_efficiency}
\setlength{\tabcolsep}{2pt}
\renewcommand{\arraystretch}{1.0}
\begin{tabular*}{\columnwidth}{@{\extracolsep{\fill}}lcccc@{}}
\toprule
\textbf{Method} & \textbf{Params (M)} & \textbf{FLOPs (G)} & \textbf{NFE} & \textbf{Latency (s)} \\
\midrule
IR-SDE~\cite{ir-sde}     & 137.15 & 380.74 & 100 & 6.008 \\
DA-CLIP~\cite{da-clip}   & 231.76 & 142.26 & 100 & 4.733 \\
DiffUIR~\cite{diffuir}   & 36.26  & 119.17 & 3   & 0.154 \\
TPGDiff~\cite{tpgdiff}   & 260.62 & 264.93 & 100 & 4.719 \\
\midrule
FA-TPGDiff               & 141.37 & 152.30 & 100 & 5.427 \\
\bottomrule
\end{tabular*}
\end{table}

\subsection{Computational Efficiency Analysis}
We evaluate all methods on a single NVIDIA A100 GPU using $256\times256$ images. As shown in Table~\ref{tab:computational_efficiency}, FA-TPGDiff relies on fewer pretrained encoders than TPGDiff, reducing the parameter count and estimated FLOPs by 45.76\% and 42.51\%, respectively. However, its end-to-end inference latency increases by 15.00\% under the same 100-step sampling setting. Although both models extract priors once per image, the additional spatial feature interactions and neighborhood aggregation introduced by APM at each denoising step may contribute to this increase.
\subsection{Analysis of Prior Learning and Modulation}
\paragraph{Analysis of Degradation Priors}
To assess the complementarity of the three statistical descriptors in MDEL, we analyze 200 pairs of clean and degraded images for each degradation type. As shown in Fig.~\ref{fig:degradation_prior}, haze and low light induce similar response changes in some high-frequency channels but opposite mean shifts in the low-frequency RGB channels. Rain and snow both induce small response changes, yet their residual variations exhibit markedly different distributions across frequency bands. Thus, mean shifts and residual variations complement response changes, providing a more comprehensive characterization of degradation effects. Table~\ref{tab:fine_grained} further shows that removing multiband statistical supervision slightly degrades restoration performance across all four metrics.

\begin{figure}[!htb]
    \centering
    \includegraphics[width=\linewidth]{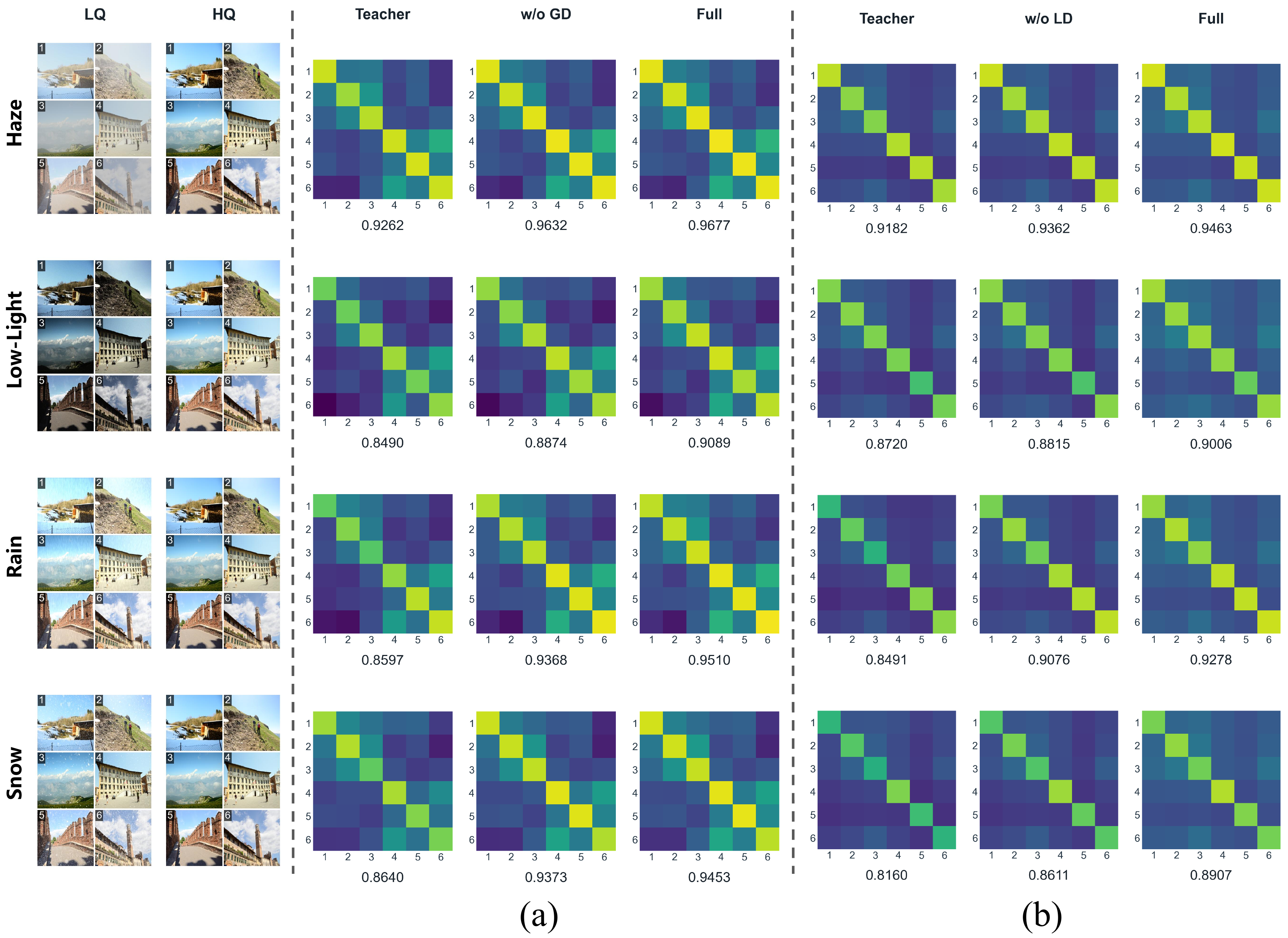}
    \caption{Analysis of semantic priors under four degradation conditions. Cosine similarity matrices illustrate the effects of (a) global distillation (GD) and (b) local distillation (LD). Values below each matrix indicate the mean diagonal similarity.}
    \label{fig:gd-ld}
\end{figure}

\paragraph{Analysis of Semantic Priors}
To assess the consistency of semantic representations between clean and degraded images, we compute the cosine similarity between the semantic features of each clean image and its degraded counterpart at both the image and patch levels. As shown in Fig.~\ref{fig:gd-ld}, the full model achieves higher mean diagonal similarity than the pretrained teacher and the corresponding ablation variants at both levels across all four degradation conditions. These results indicate that semantic distillation enhances the consistency of global and local semantic representations between clean and degraded images. Table~\ref{tab:fine_grained} further shows that removing either global or local semantic distillation degrades restoration performance.

\begin{table}[!htb]
\centering
\caption{Quantitative comparison of encoder performance before and after structural prior learning.}
\label{tab:stru_prior_analysis}
\setlength{\tabcolsep}{4pt}
\renewcommand{\arraystretch}{1.0}
\begin{tabular}{lccc}
\toprule
\textbf{Method} & \textbf{Relation MAE}$\downarrow$ 
& \textbf{Top-1 Acc.(\%)}$\uparrow$ 
& \textbf{Equiv. Cos.}$\uparrow$ \\
\midrule
Before & 0.052480 & 85.34 & 0.6013 \\
\textbf{Ours} & \textbf{0.000646} & \textbf{98.95} & \textbf{0.9884} \\
\midrule
Improvement & $\downarrow$98.77\% & $\uparrow$15.95\% & $\uparrow$64.38\% \\
\bottomrule
\end{tabular}
\end{table}

\paragraph{Analysis of Structural Priors}
We compare the trained structural encoder with its randomly initialized counterpart. As shown in Table~\ref{tab:stru_prior_analysis}, training reduces the mean absolute error between neighborhood relations of paired clean and degraded images by 98.77\% and increases top-1 spatial matching accuracy from 85.34\% to 98.95\%. The cosine similarity between geometrically aligned features also increases from 0.6013 to 0.9884. These results indicate that structural prior learning enhances neighborhood consistency, spatial discriminability, and geometric equivariance.
\paragraph{Analysis of Adaptive Prior Modulation}
Fig.~\ref{fig:apm_evolution} shows spatiotemporal variations in modulation responses across degradations. DAM exhibits higher spatial gate values for dehazing than for deraining throughout reverse diffusion. SGAM's global semantic weight generally decreases early in reverse diffusion, then rebounds for deraining, desnowing, and low-light enhancement. DSRM's directional selectivity, measured as one minus the normalized entropy of the eight neighborhood weights, increases from $t=10$ to $t=1$ for deraining but decreases for low-light enhancement. These variations illustrate how APM adapts the guidance from fixed priors to the evolving restoration state. Consistent performance drops across all three ablations in Table~\ref{tab:apm} further support this adaptation's effectiveness.

\subsection{Limitations and Future Work}
Since CDD-11 experiments cover only degradation combinations seen during training, FA-TPGDiff's generalization to unseen combinations remains unverified. Moreover, FPL relies on paired clean and degraded images, which are often difficult to obtain in real-world settings. Multi-step reverse diffusion incurs inference latency, further limiting real-time applications. Future work will explore self-supervised prior learning from unpaired data to improve generalization to unseen degradations and their combinations. We will also explore efficient diffusion sampling and lightweight prior modulation to reduce inference latency while maintaining restoration quality.

\section{Conclusion}
We propose FA-TPGDiff, a fine-grained and adaptive triple-prior guided diffusion framework for unified image restoration. FPL learns fine-grained representations of degradation and image content through multiband statistical supervision, global and local semantic distillation, and multi-scale neighborhood relation alignment. APM adaptively adjusts guidance from the three priors using current denoising features and the diffusion timestep to accommodate the evolving restoration state. Extensive experiments on single-degradation, multi-degradation, and composite-degradation image restoration validate FA-TPGDiff's effectiveness. Results on medical and remote sensing images further demonstrate its applicability across imaging domains, while zero-shot underwater image enhancement experiments provide preliminary evidence of its generalization to unseen degradations.

\small
\bibliographystyle{IEEEtran}
\bibliography{main}

\end{document}